\documentclass[letterpaper]{article} 
\usepackage{aaai2027}  
\usepackage[hyphens]{url}  
\usepackage{graphicx} 
\usepackage{natbib}  
\usepackage{caption} 
\usepackage{algorithm}
\usepackage{algorithmic}
\usepackage{amsfonts}
\usepackage{amsmath}
\usepackage{amssymb}
\usepackage{multirow}
\usepackage{placeins}
\usepackage{xcolor}
\usepackage{makecell}
\usepackage{hyperref}

\usepackage{newfloat}
\usepackage{listings}
\DeclareCaptionStyle{ruled}{labelfont=normalfont,labelsep=colon,strut=off} 
\floatstyle{ruled}
\newfloat{listing}{tb}{lst}{}
\floatname{listing}{Listing}

\usepackage{booktabs}

\title{DAMG: Difficulty-Aware Model Growth for Efficient Large Language Model Pre-Training}
\author{
    Renxing Chen\textsuperscript{\rm 1,\rm 2}\equalcontrib,
    Hongjian Fang\textsuperscript{\rm 3}\equalcontrib,
    Meng Li\textsuperscript{\rm 1,\rm 2},
    Han Zhu\textsuperscript{\rm 2},
    Qinghao Hu\textsuperscript{\rm 1,\rm 2},
    Xing Lan\textsuperscript{\rm 4},
    Peisong Wang\textsuperscript{\rm 1,\rm 2}\corresponding
}
\affiliations{
    \textsuperscript{\rm 1}C$^2$DL, Institute of Automation, Chinese Academy of Sciences\\
    \textsuperscript{\rm 2}University of Chinese Academy of Sciences\\
    \textsuperscript{\rm 3}Beijing National Research Center for Information Science and Technology \\
    \textsuperscript{\rm 4}Northeastern University
}

\begin{document}

\maketitle

\begin{abstract}
Pre-training large language models (LLMs) from scratch requires computational resources, making efficient model scaling an important problem. Existing model growth methods provide a practical alternative by expanding a smaller pretrained model into a larger one, but they mainly focus on structural expansion and parameter reuse while leaving the training data distribution unchanged. This creates a mismatch between model growth and training difficulty, since newly expanded models require training signals at different stages of continued pre-training. To address this problem, we propose \textbf{D}ifficulty-\textbf{A}ware \textbf{M}odel \textbf{G}rowth (\textbf{DAMG}), a growth based pre-training framework that jointly considers model expansion and difficulty-aware data scheduling. DAMG expands model capacity through depth and width growth. Middle layer replication with an auxiliary residual gate is used for depth expansion, while progressive sparse updates are applied during width expansion to regulate the optimization of newly added parameters. Additionally, before training, DAMG estimates sample difficulty offline using a fixed scorer, and couples cumulative difficulty-aware data scheduling with progressive depth and width expansion to introduce harder samples incrementally as model capacity grows. Results show that DAMG reaches the target validation loss with 42.5\% fewer cumulative training FLOPs than training from scratch and achieves the highest average downstream score among the compared methods, improving it by 4.93\% across 10 benchmarks.

\end{abstract}


\section{Introduction}
\label{sec:introduction}

Large language models (LLMs) have achieved strong performance across diverse tasks by scaling model size, data volume, and training compute, but this paradigm makes pre-training increasingly expensive and difficult to iterate~\citep{kaplan2020scaling,zhuge2024towards}. Compute optimal analysis further shows that model size and training tokens must be carefully balanced under a fixed compute budget, so inefficient training trajectories can lead to substantial waste at scale~\cite{hoffmann2022training}. Model growth provides a practical alternative to training each larger model from scratch. It starts from a pretrained source model and expands it into a larger model, reusing inherited parameters and representations. Early work on function preserving transformations showed that neural networks can be widened or deepened while preserving learned behavior~\cite{chen2015net2net}. This idea has been extended to Transformer pre-training through reusable initialization, learned growth mappings, and stacking based depth expansion~\citep{chen2022bert2bert,wang2023learning,du2024stacking}. These studies suggest that a well trained source model can provide a useful prior for efficient large model pre-training.

Despite this progress, most existing growth methods focus on architectural expansion and parameter initialization. Recent studies have explored depth growth through stacking, block expansion, and layer scaling, as well as width growth through parameter reuse and dimension expansion~\citep{du2024stacking,wu2024llama,samragh2024scaling,yang2025lesa,cao2025progressive}. These methods improve the mechanics of model growth, but they usually treat the training corpus as a fixed distribution during continued pre-training. This fixed-distribution design does not account for the successive architectural and parameter-space changes introduced during model growth. In this work, easy samples refer to examples with low predictive uncertainty and small prediction error, while difficult samples induce higher uncertainty or larger prediction error. Introducing difficult samples immediately after expansion may complicate the optimization of newly added parameters. If easy samples remain overrepresented too long, the expanded model may fail to exploit its increased capacity.

Data scheduling provides a natural way to address this mismatch. Curriculum learning has shown that ordering samples from easier to harder can improve optimization~\cite{bengio2009curriculum}. Recent studies on language model pre-training examine difficulty-aware curricula, vocabulary curricula, and data-mixture optimization~\citep{zhang2026beyond,yu2025scaling,elgaar2026curriculum}. Curriculum-guided layer scaling further connects data difficulty with progressive model expansion~\cite{singh2025curriculum}. However, how difficulty scheduling should interact with alternating depth and width expansion, as well as the optimization of newly introduced parameters, remains less explored. We therefore ask: \emph{how should data difficulty be matched to successive stages of model expansion?}

This paper addresses this challenge with \textbf{D}ifficulty-\textbf{A}ware \textbf{M}odel \textbf{G}rowth (DAMG), a growth based pre-training framework that aligns structural growth with difficulty-aware data scheduling. Starting from a pretrained causal Transformer, DAMG enlarges model capacity through depth and width expansion. Depth expansion uses middle layer replication with an auxiliary residual gate to introduce additional Transformer layers, while width expansion enlarges feature dimensions with progressive sparse updates for newly added parameters. DAMG estimates sample difficulty from the model predictive distribution using entropy and negative log likelihood, partitions the corpus into ordered difficulty levels, and gradually shifts training from easier to harder samples in later growth stages.

Our main contributions are summarized as follows:
\begin{itemize}
\item We propose DAMG, a unified model growth framework for efficient language model pre-training, which integrates depth expansion, width expansion, and progressive sparse updates within a single continued pre-training process.

\item A difficulty-aware data scheduling strategy is introduced to estimate sample difficulty from the model predictive distribution and organize the training corpus into ordered difficulty levels.

\item Experiments show that DAMG reaches the target validation loss with 42.5\% fewer cumulative training FLOPs than Scratch and achieves the best average downstream score (+4.93\%) across ten benchmarks. Ablations evaluate the contribution of each key component.
\end{itemize}

\section{Related Work}
\label{sec:related_work}

\subsection{Growth based pre-training for LLMs}
Growth based pre-training aims to reduce the cost of large scale model training by reusing parameters and representations from smaller or previously trained models. Early work on function preserving transformations, such as Net2Net~\cite{chen2015net2net} and Network Morphism~\cite{wei2016network}, showed that neural networks can be widened or deepened without discarding acquired knowledge. This idea was later extended to Transformer pre-training via progressive stacking~\cite{gong2019efficient}, layer-wise training~\cite{yang2020progressively}, reusable initialization for pretrained language models~\cite{chen2022bert2bert}, and staged training strategies~\cite{shen2022staged}. More recent studies further improve growth operators via neuron insertion~\cite{evci2022gradmax}, parameter reuse~\cite{pan2023reusing}, lossless expansion~\cite{wang2023lemon}, masked structural growth~\cite{yao2023masked}, and learned mappings for growing pretrained models~\cite{wang2023learning}.

For large language models, growth based pre-training has increasingly focused on depth expansion, width expansion, and checkpoint reuse. Representative studies include stacking based growth~\cite{du2024stacking}, block expansion~\cite{wu2024llama}, learnable layer scaling~\cite{yang2025lesa}, optimal transport based depth up scaling~\cite{cao2025progressive}, and simple depth scaling~\cite{kim2024solar}. Related efforts also study width expansion from small checkpoints~\cite{samragh2024scaling}, progressive training from scratch~\cite{pan2024preparing}, budget aware LLM training~\cite{li2023flm}, and structural reuse via sparse upcycling, pruning, MoE conversion, or dropout based scaling~\cite{komatsuzaki2022sparse,xia2023sheared,zhu2024llama,nakamura2025drop}. These methods mainly optimize architecture, initialization, checkpoint conversion, or stage design; related Transformer-efficiency work also considers timestep-aware caching~\cite{mei2026hicache}, while training data distributions often remain fixed or loosely coupled to growth.

\subsection{Curriculum learning and data scheduling}
Curriculum learning studies how training samples can be organized by difficulty, competence, or learning progress instead of being presented in a uniformly random order. The classic easy to hard paradigm was introduced by \citet{bengio2009curriculum} and later extended via self paced learning~\cite{kumar2010self}, automated curricula~\cite{graves2017automated}, transfer based curriculum design~\cite{weinshall2018curriculum}, and competence based scheduling~\cite{platanios2019competence}. In language modeling, natural language processing, and large language models, curriculum strategies have been explored via neural machine translation curricula~\cite{zhang2018empirical}, curriculum language modeling~\cite{campos2021curriculum}, length based scheduling~\cite{nagatsuka2023length}, infant inspired curriculum design~\cite{martinez2023climb}, low resource pre-training~\cite{mi2023mmi01}, and multilingual curriculum comparison~\cite{pucci2023all}.

Recent LLM studies extend curriculum learning from sample ordering to broader data centric pre-training. Existing work has investigated data selection, quality aware scoring, collaborative selection, variable length curricula, data quality integration, data mixture optimization, and adaptive mixture frameworks~\cite{xie2023data,wettig2024qurating,bai2024multi,pouransari2024dataset,liangyu2025fire,chen2024aioli,xie2025chameleon,jin2025efficient}. More targeted studies show that difficulty-aware scheduling can improve convergence efficiency~\cite{zhang2026beyond}, vocabulary organization can serve as a curriculum signal, and optimized curricula can stabilize training. CGLS is the closest prior work, coupling curriculum scheduling with progressive depth scaling~\cite{singh2025curriculum}. DAMG differs by alternating depth and width expansion, combining gated depth growth with progressive sparse updates for width growth, and applying a fixed, offline-scored curriculum cumulatively across stages. Our contribution is this broader coordination, rather than the general idea of combining curriculum learning and model growth.

\section{Methodology}

\FloatBarrier
\begin{figure*}[htbp]
\centering
\includegraphics[width=0.98\textwidth]{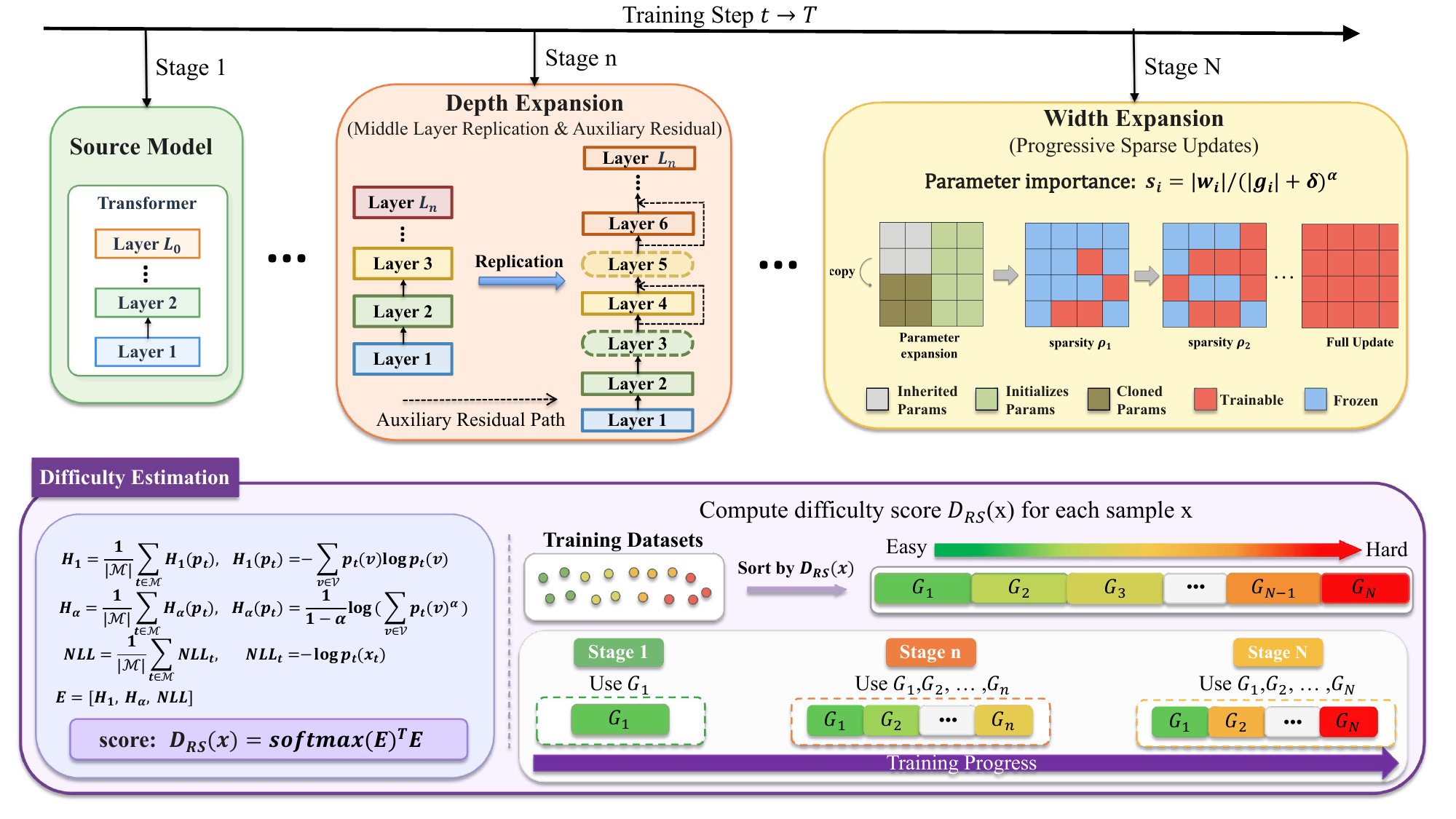}
\caption{Overview of DAMG. The source Transformer is expanded along the depth and width dimensions, while difficulty-aware data scheduling adjusts the training distribution during continued pre-training.}
\label{fig:method}
\end{figure*}

We aim to efficiently grow a pretrained small causal Transformer into a larger model using DAMG. The main challenge is that model growth changes both the parameter space and the optimization state, so directly adding layers or hidden dimensions and exposing the expanded model to difficult samples too early can slow convergence. As shown in Figure~\ref{fig:method}, DAMG addresses this issue through a coordinated growth process, where structural expansion enlarges model capacity, progressive sparse updates regulate the optimization of newly introduced parameters, and difficulty-aware scheduling gradually increases sample difficulty as training proceeds. These components are designed to make capacity growth and training signal complexity evolve together rather than acting as independent modifications. Algorithm~\ref{alg:damg} summarizes the complete procedure.

\subsection{Auxiliary Residual-Gated Depth Expansion}
\label{subsec:depth_expansion}

Depth expansion increases model capacity by inserting additional Transformer layers. Prior methods commonly duplicate, stack, or interpolate existing layers~\citep{du2024stacking,yang2025lesa,cao2025progressive,kim2024solar}. DAMG also clones selected middle layers, but integrates each clone through an auxiliary residual gate that initially activates the cloned computation and then progressively suppresses its contribution, allowing the inherited path to gradually dominate the expanded network.

Let the $L$ Transformer layers of the source model be denoted by $\{B_1,\ldots,B_L\}$. We partition them into lower, middle, and upper regions. The lower and upper layers are kept unchanged, while selected middle layers are replicated. This design follows the observation that lower layers tend to capture local representations and upper layers are closer to final prediction, whereas middle layers are more suitable for increasing abstraction capacity with less disruption~\cite{cao2025progressive,kim2024solar}.

For each selected middle block $B_i$, DAMG inserts a cloned block $\widetilde{B}_{i+1}$ immediately after it. The cloned block is initialized by copying the full state dictionary of $B_i$, including attention, feed forward, and normalization parameters. To keep the initial forward computation unchanged after depth expansion, the residual output projections in the cloned block are initialized to zero, including the attention output projection and the final feed forward projection. With this initialization, the cloned block initially behaves as an identity mapping on its residual branch, limiting disruption to inherited representations while keeping the clone in the expanded main path. Positional encoding parameters are not newly introduced during depth expansion, and RoPE follows the target model configuration.

Let $h_i$ denote the hidden state entering the inherited block $B_i$ along the expanded main path; it already includes the outputs of any preceding cloned blocks. Let $\widetilde{B}_{i-1}$ denote a cloned middle block and $\widetilde{h}_{i-1}$ its input on the auxiliary branch. The output state $\widetilde{h}_{i+1}$ is obtained by applying $B_i$ and adding the gated auxiliary residual:
\begin{equation}
    \widetilde{h}_{i+1}
    =
    B_i(h_i)
    +
    \alpha_{i}(t)
    \left(
    \widetilde{B}_{i-1}(\widetilde{h}_{i-1})
    -
    \widetilde{h}_{i-1}
    \right).
\end{equation}
Here, $\widetilde{B}_{i-1}(\widetilde{h}_{i-1})-\widetilde{h}_{i-1}$ is the auxiliary residual produced by the cloned block. This formulation keeps the output of the inherited non-cloned path as the main computation and injects the cloned branch only through a gated residual term. The coefficient $\alpha_{i}(t)$ controls the contribution of this auxiliary residual during the depth expansion stage $T_s$.
\begin{equation}
    \alpha_i(t)
    =
    \alpha_{\max}
    \cdot
    \frac{1+\cos(\pi t/T_s)}{2},
    \qquad
    0 \le t \le T_s .
\end{equation}
The gate, with $\alpha_{\max}$ fixed at 1, follows the depth expansion phase step and is independent of optimizer warmup. It gradually removes the auxiliary residual to mitigate redundancy and stabilize information propagation, while the cloned blocks remain active in the main path during subsequent training and inference.

\subsection{Width Expansion with Progressive Sparse Updates}
\label{subsec:width_expansion}

Width expansion increases model capacity without adding Transformer layers by enlarging the dimensions of hidden states, attention projections, and feed-forward layers. Existing methods mainly focus on function-preserving transformations or learned parameter mappings~\citep{chen2015net2net,wang2023learning,samragh2024scaling}. However, initialization alone does not determine how the widened parameter space should be optimized during continued pre-training.

\begin{figure}[t]
    \centering
    \includegraphics[width=0.98\linewidth]{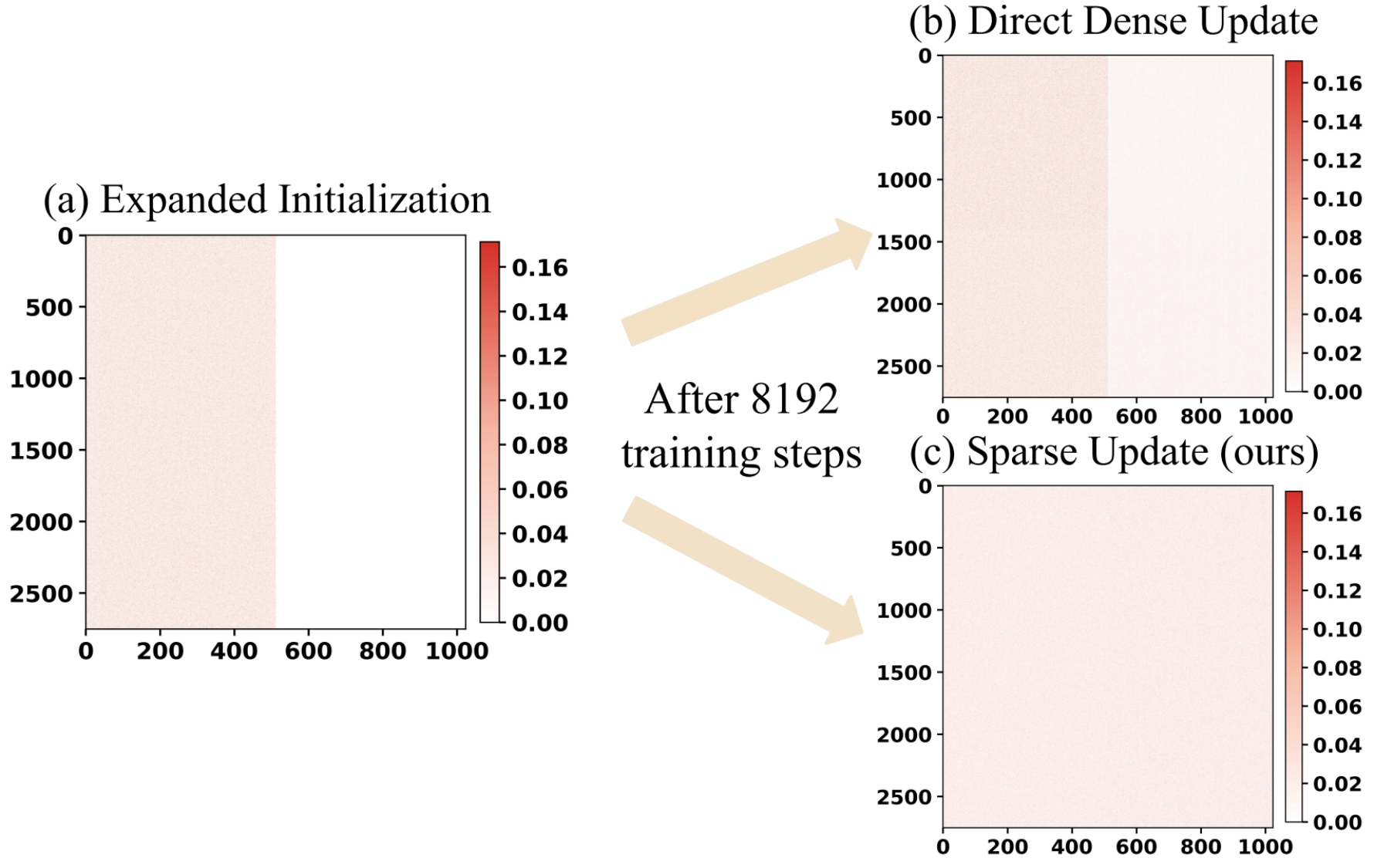}
    \caption{Width expansion dynamics of the value projection matrix. The inherited region remains structured at initialization. At convergence after 8,192 training steps, progressive sparse updates produce a more concentrated weight-magnitude pattern than direct dense training. Heatmaps show absolute weight values.}
    \label{fig:width_expansion_dynamics}
\end{figure}

Width expansion creates an asymmetric optimization state: inherited parameters encode useful representations, whereas newly introduced parameters provide additional capacity but have not been optimized within the inherited representation space. Figure~\ref{fig:width_expansion_dynamics}(a) illustrates this asymmetry. At initialization, the inherited submatrix retains a structured magnitude pattern, whereas the expanded region remains near zero. After direct dense training, as shown in Figure~\ref{fig:width_expansion_dynamics}(b), parameter magnitudes appear across a broader portion of the added dimensions. This observation motivates treating width growth as a gradual capacity-release problem, in which inherited representations serve as an optimization anchor while newly added dimensions are progressively integrated.

For a source weight matrix $W\in\mathbb{R}^{m\times n}$ and its widened version $W'\in\mathbb{R}^{m'\times n'}$, where $m'\geq m$ and $n'\geq n$, DAMG preserves the inherited submatrix and initializes newly introduced input dimensions near zero:
\begin{equation}
    W'_{1:m,1:n}=W,
    \qquad
    W'_{1:m,n+1:n'}=\epsilon,
    \qquad
    \epsilon \ll 1 .
\end{equation}
Additional output rows are copied from the constructed portion of $W'$, reusing learned feature templates instead of introducing unrelated random directions.

Structural expansion specifies how source parameters are embedded into the widened tensor, whereas initialization determines the values assigned to newly created coordinates. Progressive sparse updates are applied afterward and therefore regulate post-expansion optimization rather than initialization. The proposed mapping does not guarantee exact functional equivalence, although it preserves the inherited submatrix and limits the initial influence of newly introduced dimensions. This trade-off is acceptable because expansion is followed by continued pre-training: copied rows reuse source feature patterns, while the added capacity is subsequently adapted to the target architecture. Compared with training the target model from scratch, this provides a controlled transfer of source knowledge.

The same principle is applied across modules. Token embeddings zero-initialize new dimensions, normalization parameters initialize new entries to one, and attention and feed-forward projections follow the inherited-submatrix and copied-row rule. Detailed module-wise operations are provided in Appendix~\ref{app:module_expansion_details}.

DAMG applies progressive sparse updates to the full set of trainable parameters $M$, including inherited and newly introduced parameters. Let $\rho_t\in[0,1)$ denote the update sparsity at step $t$. For each parameter $w_i\in M$ with gradient $g_i$, its release score is
\begin{equation}
s_i=
\frac{|w_i|}
{\left(|g_i|+\delta\right)^{\alpha}},
\end{equation}
where $\alpha$ controls gradient sensitivity and $\delta$ ensures numerical stability. The score prioritizes parameters with larger magnitudes and smaller instantaneous gradients; it is a release heuristic, not a measure of permanent importance.

At stage $t$, only the top $k$ parameters according to $s_i$ receive effective updates:
\begin{equation}
k=
\left\lfloor
(1-\rho_t)|M|
\right\rfloor .
\end{equation}
Here, $\rho_t$ denotes the update sparsity at training step $t$, defined as the fraction of candidate parameters temporarily masked from optimization. These parameters still participate in the forward pass. As $\rho_t$ decreases, more parameters are released until the complete widened model is optimized densely. This process removes no parameters and differs from pruning.

As shown in Figure~\ref{fig:width_expansion_dynamics}(c), progressive sparse updates throughout the width expansion phase produce a more concentrated weight-magnitude pattern than direct dense training, suggesting that progressive sparse updates provide a more organized use of the widened parameters.

\subsection{Difficulty-Aware Data Scheduling}
\label{subsec:data_schedule}

Structural growth changes the architecture and trainable parameter space across stages, while standard continued pre-training typically retains a fixed data distribution. We hypothesize that progressively increasing sample difficulty can better accompany these structural transitions~\citep{bengio2009curriculum,zhang2026beyond,singh2025curriculum,elgaar2026curriculum}. DAMG therefore couples model growth with difficulty-aware data scheduling, introducing harder samples in later growth stages. We compute difficulty scores offline with a fixed \texttt{microsoft/phi-2} scorer as a data preprocessing step and cache them before training. Using a fixed external scorer keeps the difficulty partition independent of intermediate growth states and allows its reuse across model-growth experiments. This preprocessing cost is not included in reported training FLOPs.

For each training sequence $x=(x_1,\ldots,x_T)$, let $p_t(v)=p_{\theta}(v\mid x_{<t})$ denote the next token distribution over vocabulary item $v\in\mathcal{V}$ at position $t$, and let $\mathcal{M}_x$ denote the valid token positions in $x$. We measure sample difficulty using three signals from the model predictive distribution. The Shannon entropy is defined as
\begin{equation}
H_1=\frac{1}{|\mathcal{M}|}\sum_{t\in\mathcal{M}} H_1(p_t),
\,
H_1(p_t)=-\sum_{v\in\mathcal{V}} p_t(v)\log p_t(v).
\end{equation}
A high $H_1$ indicates that the model prediction is uncertain and distributed over many candidates. The Rényi entropy of order $\alpha>1$ is defined as
\begin{equation}
H_{\alpha}=\frac{1}{|\mathcal{M}|}\sum_{t\in\mathcal{M}} H_{\alpha}(p_t),
\,
H_{\alpha}(p_t)=\frac{1}{1-\alpha}\log\!\left(\sum_{v\in\mathcal{V}} p_t(v)^{\alpha}\right).
\end{equation}
This term reflects whether the probability mass is concentrated on a small set of competitive tokens. The token level negative log likelihood is
\begin{equation}
\mathrm{NLL}=\frac{1}{|\mathcal{M}|}\sum_{t\in\mathcal{M}} \mathrm{NLL}_t,
\,
\mathrm{NLL}_t=-\log p_t(x_t).
\end{equation}
Unlike entropy based uncertainty, NLL captures prediction error on the observed token.

Before aggregation, each component is standardized using corpus level mean and variance. The three quantities are concatenated into
\begin{equation}
E=[H_1,\; H_{\alpha},\; \mathrm{NLL}],
\end{equation}
and converted into adaptive weights through
\begin{equation}
\pi_i=\frac{e^{E_i}}{\sum_j e^{E_j}}.
\end{equation}
The final difficulty score is then defined as
\begin{equation}
D_{\mathrm{RS}}=\sum_i \pi_i E_i
=
\mathrm{softmax}(E)^{\top}E.
\end{equation}
This score adaptively combines predictive uncertainty and prediction error instead of using a fixed linear combination.

After computing $D_{\mathrm{RS}}(x)$ for the training corpus, we sort all samples by difficulty and partition them into ordered groups. Continued pre-training then follows the growth process. The early stage emphasizes easier samples to stabilize inherited representations. As width expansion introduces new feature dimensions, the sampling distribution shifts toward medium difficulty samples. When the expanded model becomes more stable and expressive, harder samples are gradually introduced to better utilize the increased capacity. In this way, DAMG matches data difficulty with model capacity during growth. Easier samples suit smaller or newly expanded models with limited capacity, while harder samples are introduced later to exploit the expanded model.

\section{Experiments}
\subsection{Experimental setup}
\label{subsec:exp_setup}

\paragraph{Training datasets}
All methods are trained on MBZUAI-LLM/SlimPajama-627B-DC, a deduplicated pre-training corpus derived from SlimPajama for efficient LLM training. We use the same corpus in all experiments, so performance differences mainly reflect the growth strategy rather than data source or mixture.

\paragraph{Models}
We use the TinyLlama architecture as the backbone for all experiments~\citep{zhang2024tinyllama}. To evaluate model growth across scales, we instantiate five models with 55M, 69M, 206M, 303M, and 1.1B parameters for systematic cross-scale comparison. Since all models share the same architectural family, this setting reduces confounding factors from heterogeneous backbones. Detailed model and training configurations are provided in Appendix~\ref{app:param}.

\paragraph{Baselines}
We compare DAMG with representative growth based pre-training methods, including \textbf{bert2BERT}~\cite{chen2022bert2bert}, \textbf{Direct}~\cite{du2024stacking}, \textbf{Stack}~\cite{du2024stacking}, \textbf{MSG}~\cite{yao2023masked}, \textbf{Apollo}~\cite{pan2024preparing}, \textbf{Zero}~\cite{du2024stacking}, \textbf{LESA}~\cite{yang2025lesa}, and \textbf{SOLAR}~\cite{kim2024solar}. 
Bert2BERT, Direct, and MSG naturally support both depth and width expansion. Apollo, LESA, and SOLAR are originally designed for depth expansion, so we apply the same width expansion procedure used in DAMG while keeping their original depth growth mechanisms unchanged. The Zero baseline uses the same width expansion procedure, with depth expansion implemented by Direct style block duplication. All methods are trained with the same backbone family and training corpus.

\subsection{Results and Analysis}

\begin{figure}[t]
\centering
\includegraphics[width=0.45\textwidth]{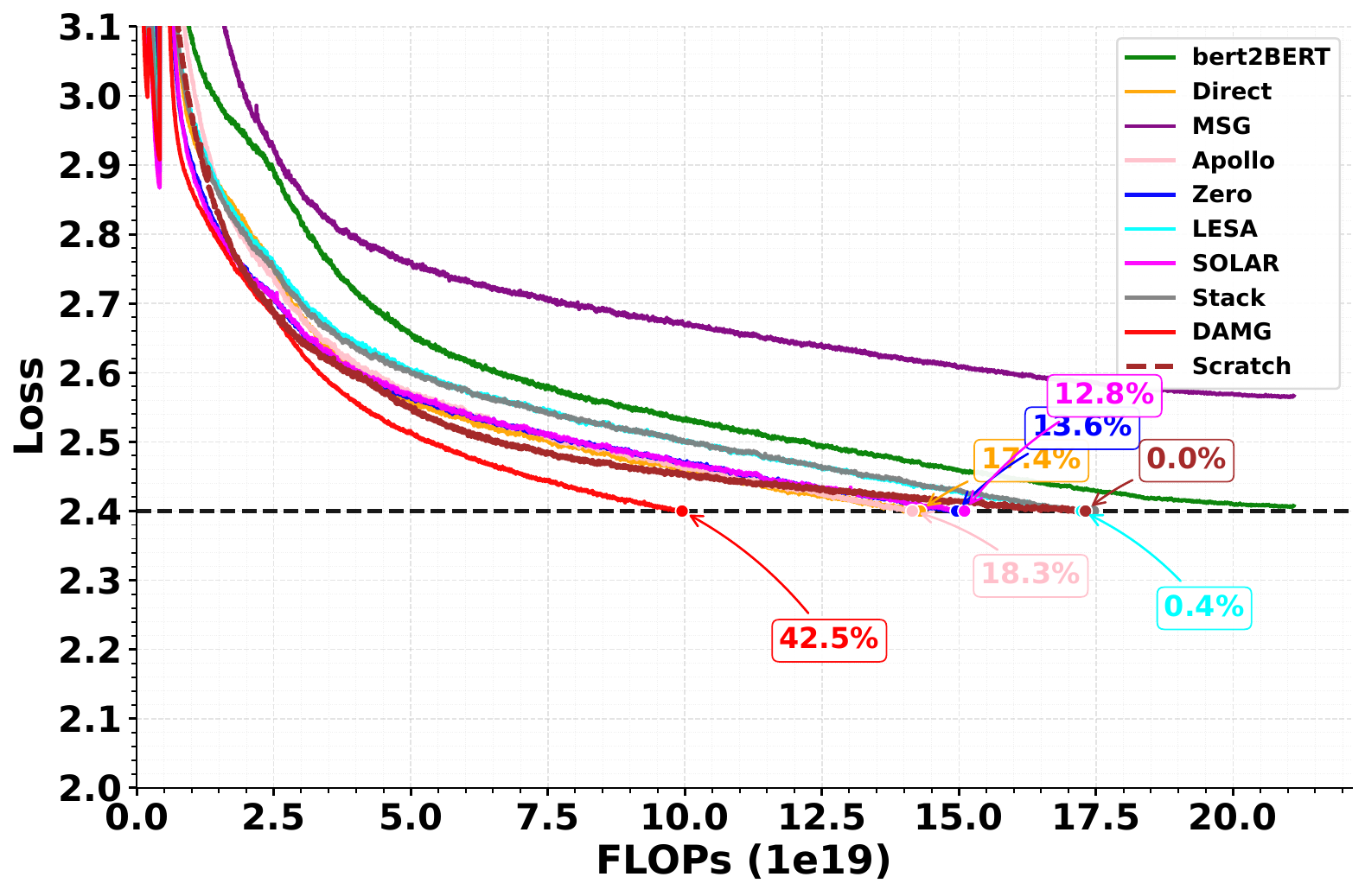}
\caption{Validation loss against cumulative training FLOPs. All methods are evaluated on the same fixed held-out validation set. DAMG reaches the target loss with 42.5\% fewer training FLOPs than Scratch.}
\label{fig:main_exp}
\end{figure}

We evaluate training efficiency using a fixed held-out validation loss against cumulative training FLOPs. This avoids comparing curriculum-dependent training-stream losses, which may be affected by easier samples in early stages. The target validation loss is set to 2.40, where most compared trajectories reach or approach the threshold within the displayed budget. Figure~\ref{fig:main_exp} shows that DAMG reaches this target with 42.5\% fewer cumulative training FLOPs than Scratch. Because all methods use the same validation batches, the difference reflects their target-loss training trajectories rather than changes in the sampled training distribution.

\begin{table*}
\centering
\footnotesize
\setlength{\tabcolsep}{2pt}
\begin{tabular}{@{}lccccccccccc|c@{}}
\toprule
Method & ARC-C & ARC-E & BLiMP & HellaSwag & LAMBADA & LogiQA & OpenBookQA & PIQA & SciQ & WinoGrande & Avg. & PPL$\downarrow$ \\
\midrule
Scratch & 25.34 & 44.61 & 79.23 & 46.14 & 38.70 & 25.81 & 31.00 & 70.18 & 70.10 & 53.59 & 48.47\,{\textcolor{black}{(0.00\%)}}  & 11.05 \\
\hline
Apollo & 25.17 & 47.81 & 79.38 & 50.18 & 39.86 & 27.34 & 32.60 & 70.67 & 71.30 & 54.62 & 49.89\,{\textcolor{red}{(+2.93\%)}}   & 10.26 \\
bert2BERT & 26.02 & 46.38 & 79.00 & 47.74 & 38.21 & 26.42 & 31.40 & 69.10 & 73.10 & 53.20 & 49.06\,{\textcolor{red}{(+1.22\%)}}  & 11.10 \\
Direct & 25.85 & 47.43 & 78.99 & 50.26 & 42.25 & 25.81 & 31.80 & 69.75 & 75.80 & 53.67 & 50.16\,{\textcolor{red}{(+3.49\%)}}  & 10.38 \\
MSG & 24.91 & 38.30 & 72.32 & 38.26 & 20.28 & 24.22 & 29.40 & 63.33 & 62.20 & 50.83 & 42.41\,{\textcolor{green!60!black}{(-12.50\%)}}  & 13.02 \\
Zero & \textbf{26.62} & 47.26 & 79.37 & 48.10 & 38.64 & 26.42 & 31.40 & 70.51 & 72.10 & 52.72 & 49.31\,{\textcolor{red}{(+1.73\%)}}  & 10.38\\
LESA & 25.77 & 47.10 & 79.21 & 49.56 & 42.62 & 27.04 & 32.20 & 70.73 & 73.50 & 53.51 & 50.12\,{\textcolor{red}{(+3.40\%)}}  & 10.71 \\
SOLAR & 25.94 & \textbf{47.90} & 79.09 & 50.06 & 40.58 & 27.04 & 32.40 & 70.35 & 74.80 & 54.62 & 50.28\,{\textcolor{red}{(+3.73\%)}}  & 10.42 \\
Stack & 25.68 & 46.89 & \textbf{79.62} & 48.66 & 39.59 & 26.88 & 32.60 & 70.18 & 75.20 & 53.04 & 49.83\,{\textcolor{red}{(+2.81\%)}}  & 10.72 \\
DAMG & 26.11 & 47.01 & 79.47 & \textbf{50.36} & \textbf{42.71} & \textbf{27.50} & \textbf{32.80} & \textbf{70.78} & \textbf{77.20} & \textbf{54.70} & \textbf{50.86}\,{\textcolor{red}{\textbf{(+4.93\%)}}}  & \textbf{10.02} \\
\bottomrule
\end{tabular}
\caption{Zero-shot performance across ten benchmarks and validation perplexity. Higher scores and lower perplexity are better.}
\label{tab:performance}
\end{table*}

Compared with other growth based methods, DAMG shows a clear acceleration advantage. Direct, Apollo, Zero, and SOLAR provide moderate improvements, while LESA brings limited acceleration and MSG remains above the target loss within the shown computational range. These results suggest that structural expansion alone is insufficient for efficient pre-training. DAMG improves the optimization trajectory by combining depth and width growth, progressive sparse updates, and difficulty-aware data scheduling.

We also evaluate downstream performance across ten benchmarks. As shown in Table~\ref{tab:performance}, DAMG obtains the best score on seven of the ten downstream benchmarks and achieves the lowest validation perplexity. Although some baselines are competitive on individual tasks, their average performance remains lower than DAMG. This indicates that DAMG improves pre-training efficiency while preserving final model quality. Additional experiments on Qwen3-8B and Llama-3.1-8B are provided in Appendix~\ref{app:large_model}.

\subsection{Ablation}
\label{subsec:ablation}

We conduct ablation studies to examine the contribution of each key component in DAMG. Unless otherwise specified, all variants use TinyLlama backbone, the same training corpus, and optimization settings as the main experiments. This setting ensures that performance differences mainly come from the corresponding design choice rather than changes in architecture, data, or training configuration.

\subsubsection{Validity of Difficulty Estimation}

We first examine whether the proposed difficulty score provides a meaningful ordering of training samples. Models of different sizes are trained on the pre-partitioned difficulty groups to assess whether their training performance follows the estimated difficulty order at each scale.

\begin{figure}[t]
\centering
\begin{minipage}{0.22\textwidth}
\centering
\includegraphics[width=\linewidth]{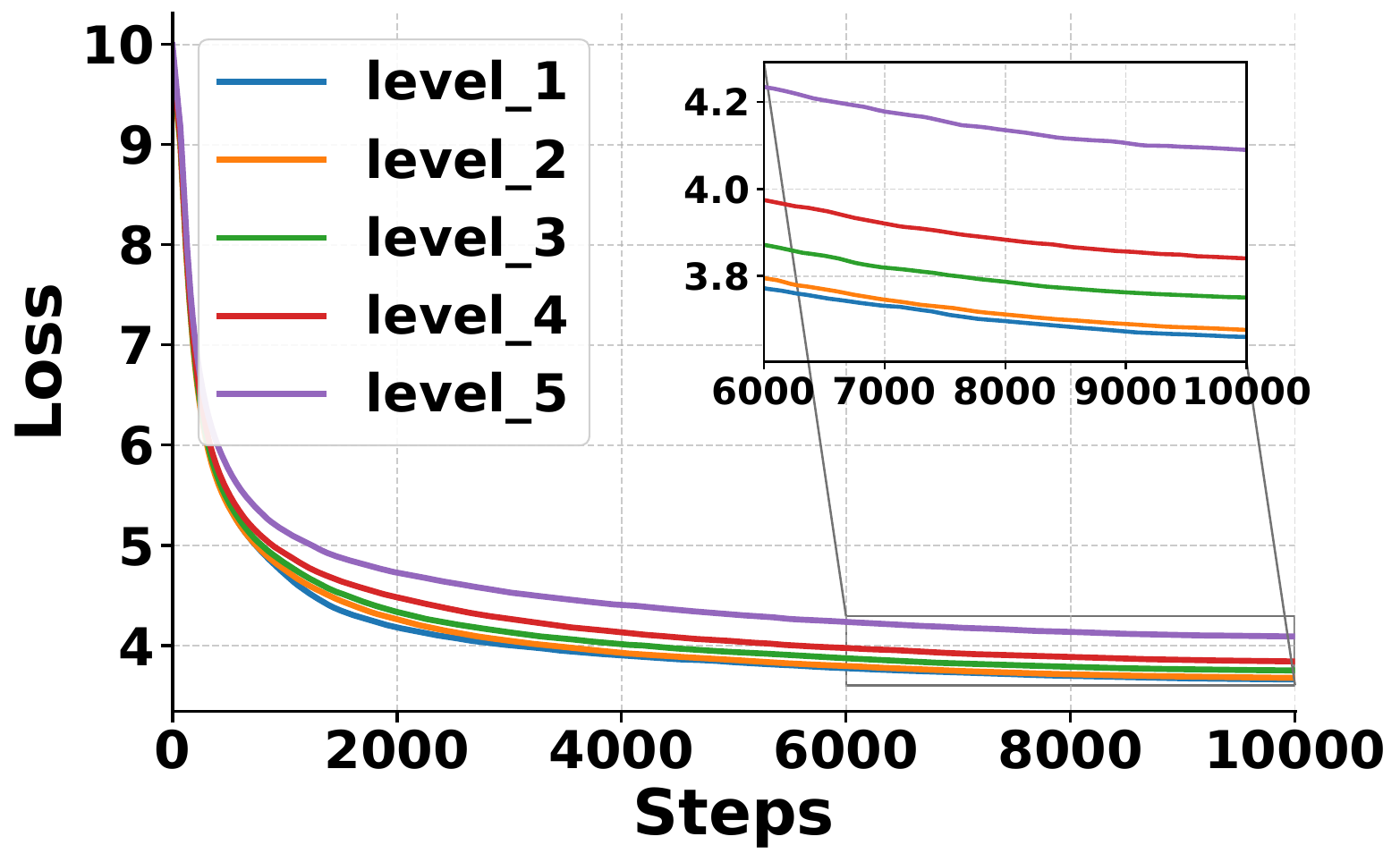}
\centerline{(a) TinyLlama-55M}
\end{minipage}
\hspace{0.01\textwidth}
\begin{minipage}{0.22\textwidth}
\centering
\includegraphics[width=\linewidth]{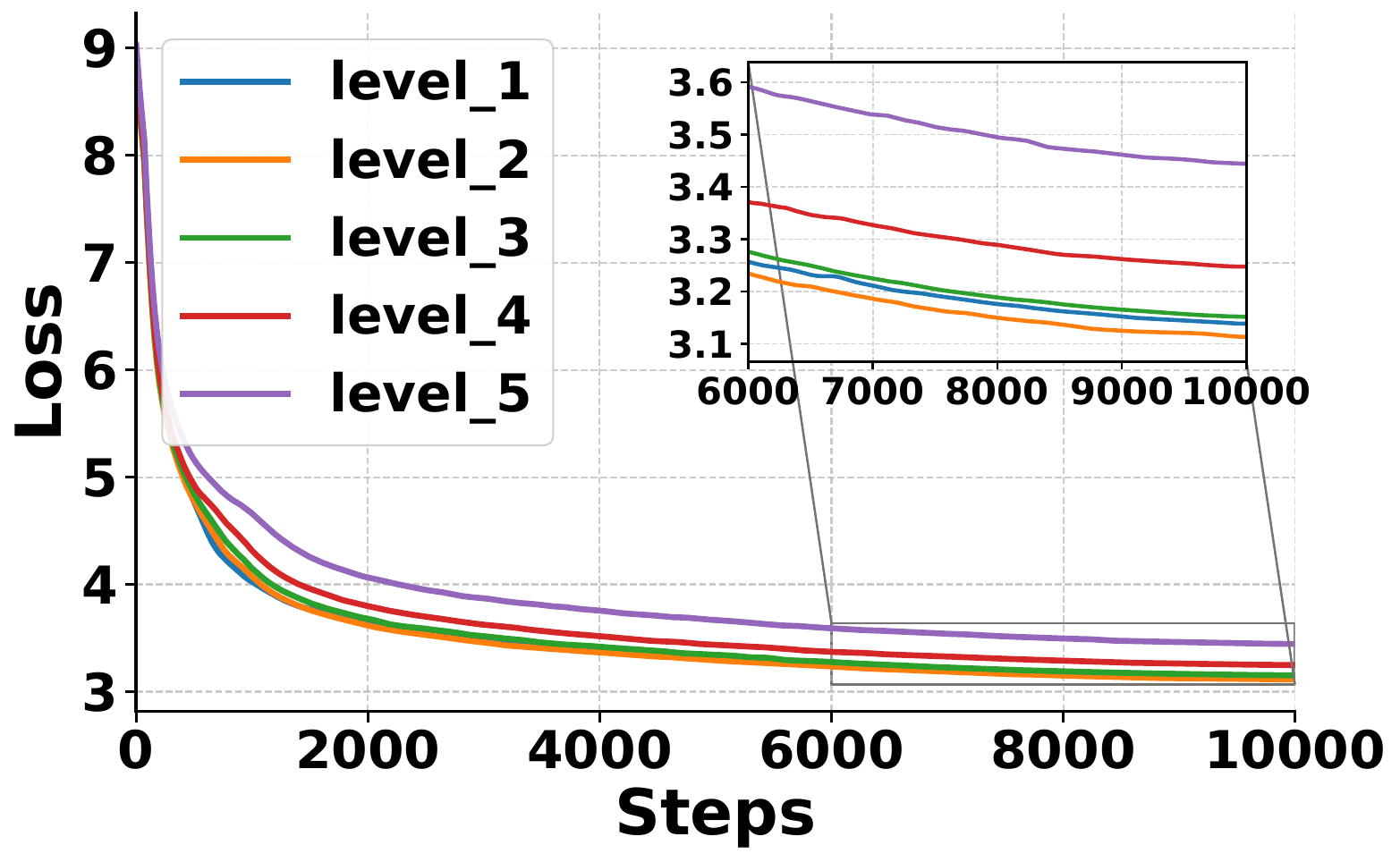}
\centerline{(b) TinyLlama-206M}
\end{minipage}
\caption{Training loss on subsets with different estimated difficulty levels. Higher levels indicate harder samples.}
\label{fig:difficulty_validity}
\end{figure}

As shown in Figure~\ref{fig:difficulty_validity}, the loss curves follow a consistent ordering across model sizes. Easier subsets converge faster and reach lower loss, while harder subsets remain higher throughout training. In particular, level\_5 consistently produces the highest loss, indicating that the score captures samples with greater optimization difficulty. This supports its use for curriculum construction, where harder samples are introduced as model capacity and training stability increase. Additional results on larger models are provided in Appendix~\ref{app:diff_datasets}.

\begin{figure}[t]
\centering
\begin{minipage}{0.20\textwidth}
\centering
\includegraphics[width=\linewidth]{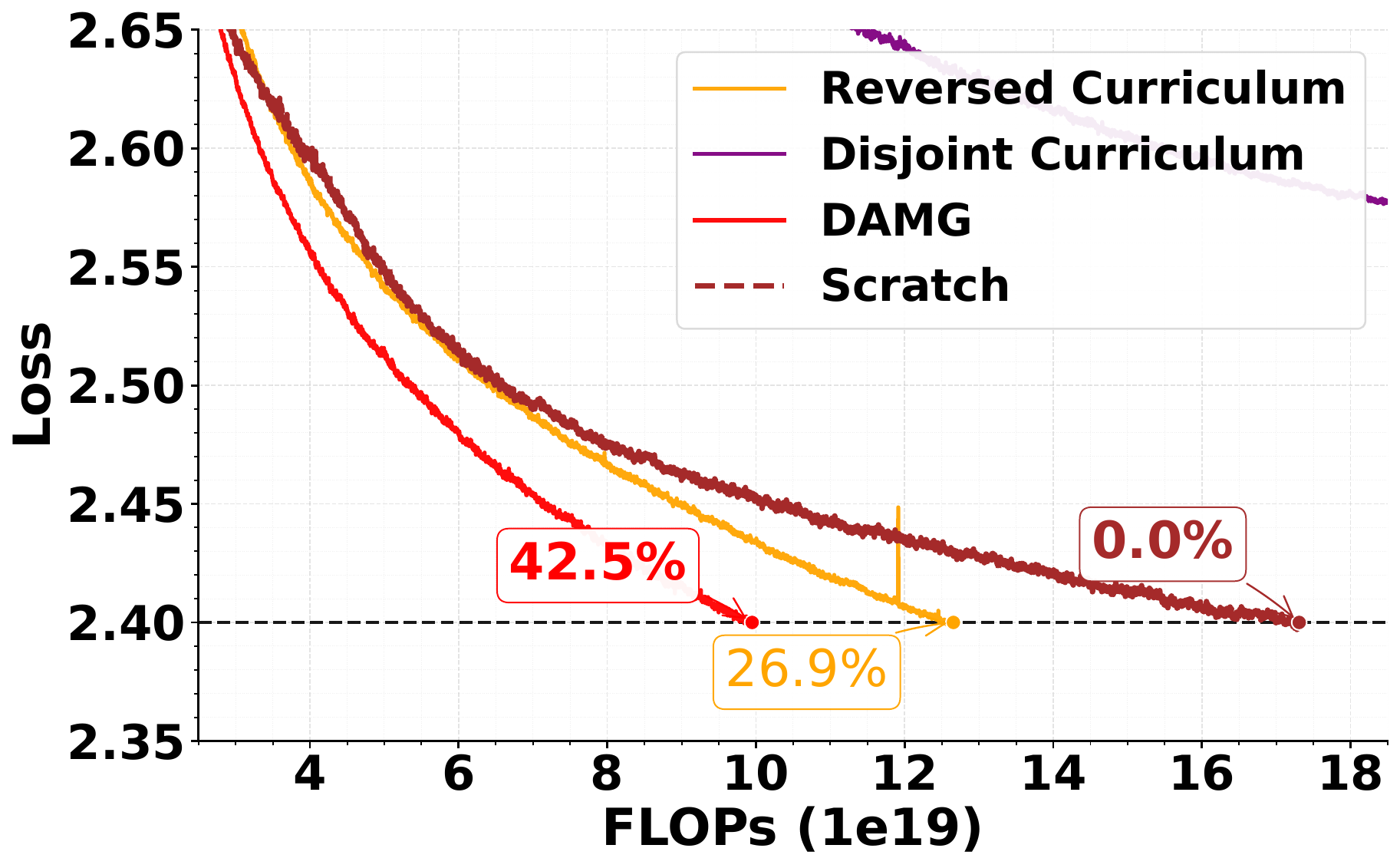}
\centerline{(a) Pre-training efficiency}
\end{minipage}
\hspace{0.01\textwidth}
\begin{minipage}{0.25\textwidth}
\centering
\includegraphics[width=\linewidth]{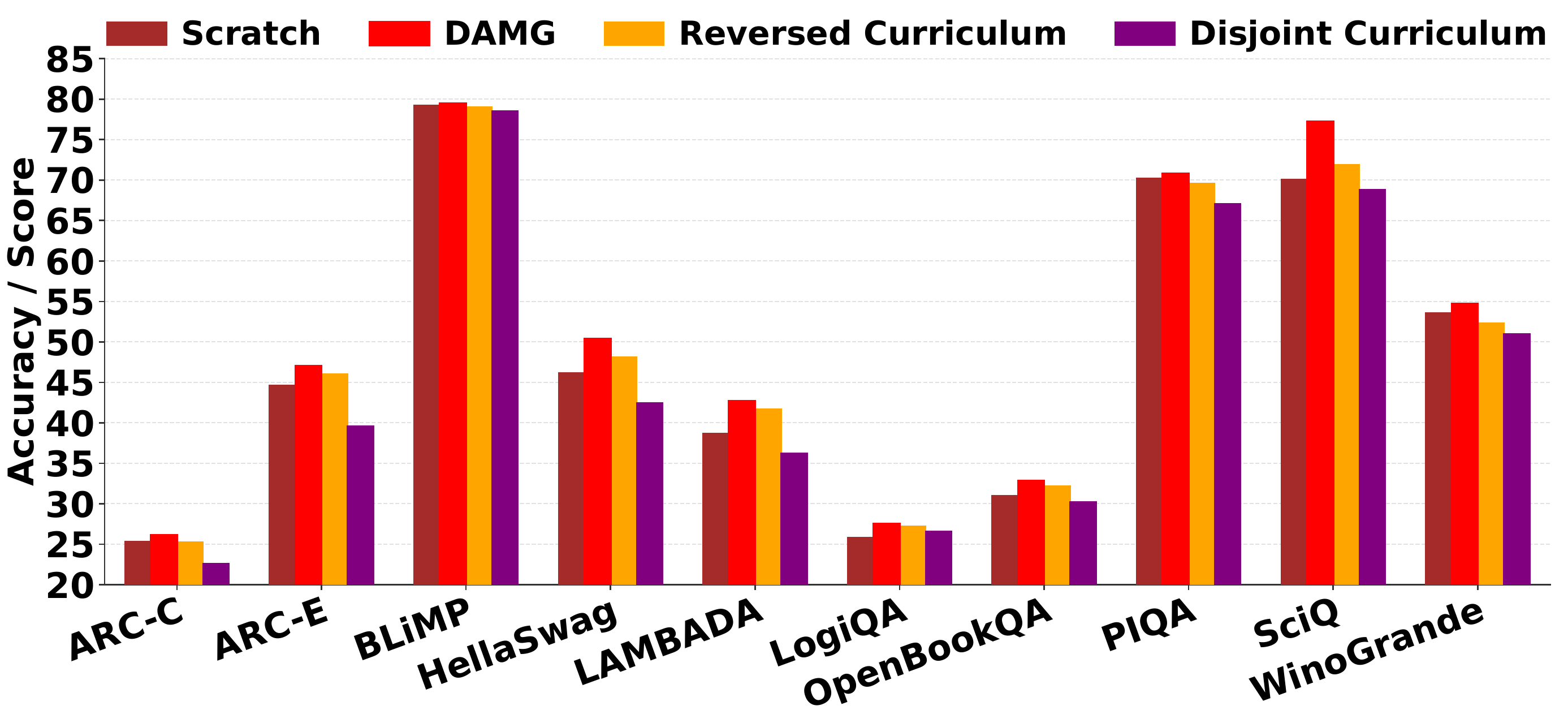}
\centerline{(b) Downstream performance}
\end{minipage}
\caption{Effect of difficulty-aware data scheduling on pre-training efficiency and downstream performance.}
\label{fig:data_schedule_ablation}
\end{figure}

\begin{figure*}[t]
\centering
\begin{minipage}{0.48\textwidth}
\centering
\includegraphics[width=\linewidth]{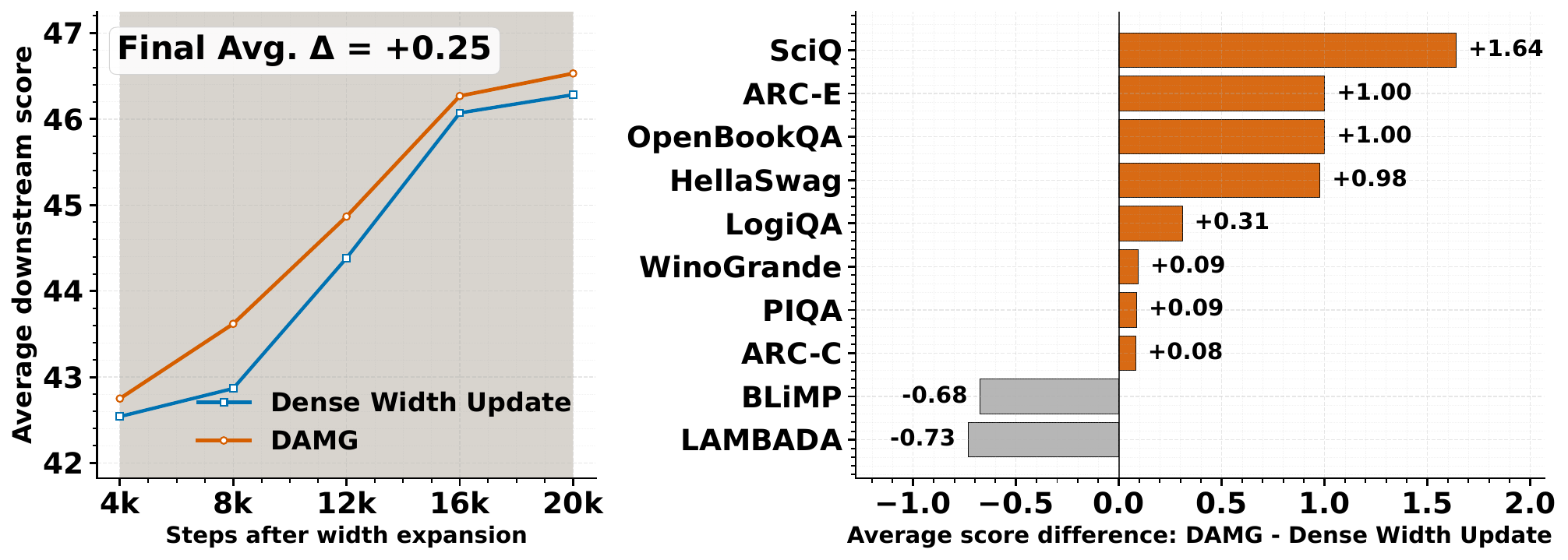}
\centerline{(a) Sparse vs. dense width updates}
\end{minipage}
\hspace{0.01\textwidth}
\begin{minipage}{0.48\textwidth}
\centering
\includegraphics[width=\linewidth]{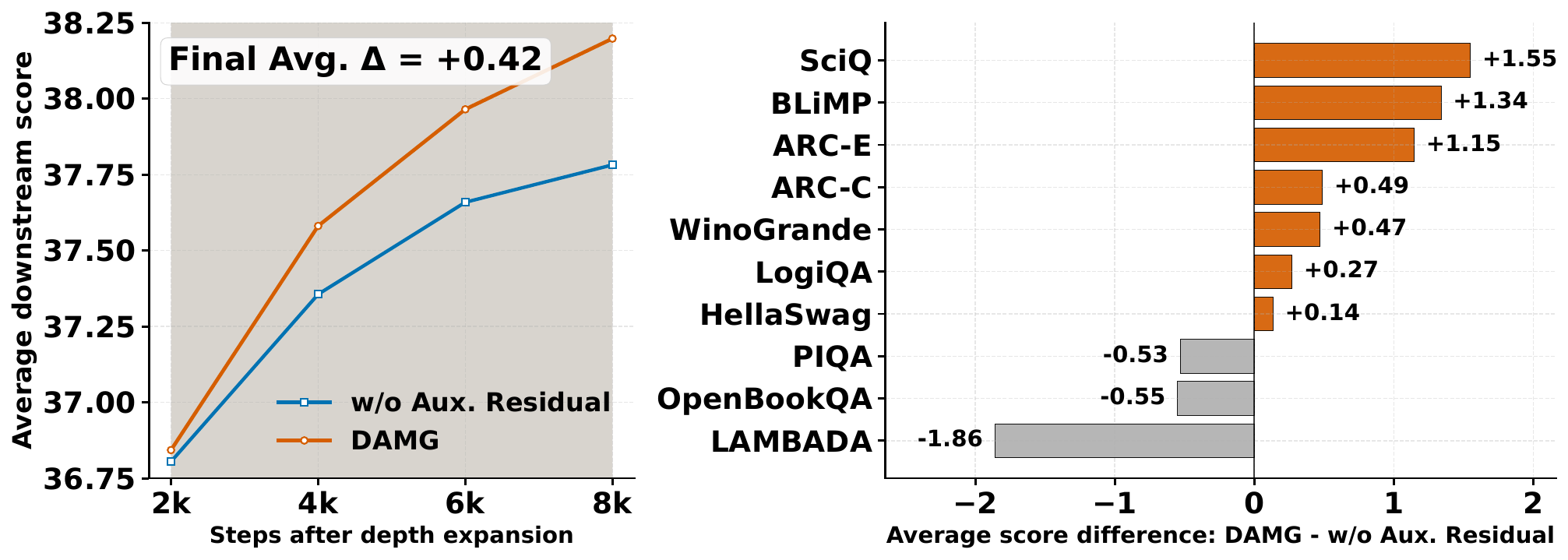}
\centerline{(b) With vs. without residual gate}
\end{minipage}
\caption{Effectiveness of width and depth expansion designs on downstream performance. Positive task-wise differences indicate improvements over the corresponding ablation variant.}
\label{fig:width_depth_downstream_ablation}
\end{figure*}

\subsubsection{Effect of Difficulty-Aware Data Scheduling}

\begin{figure}[t]
\centering
\includegraphics[width=1.0\linewidth]{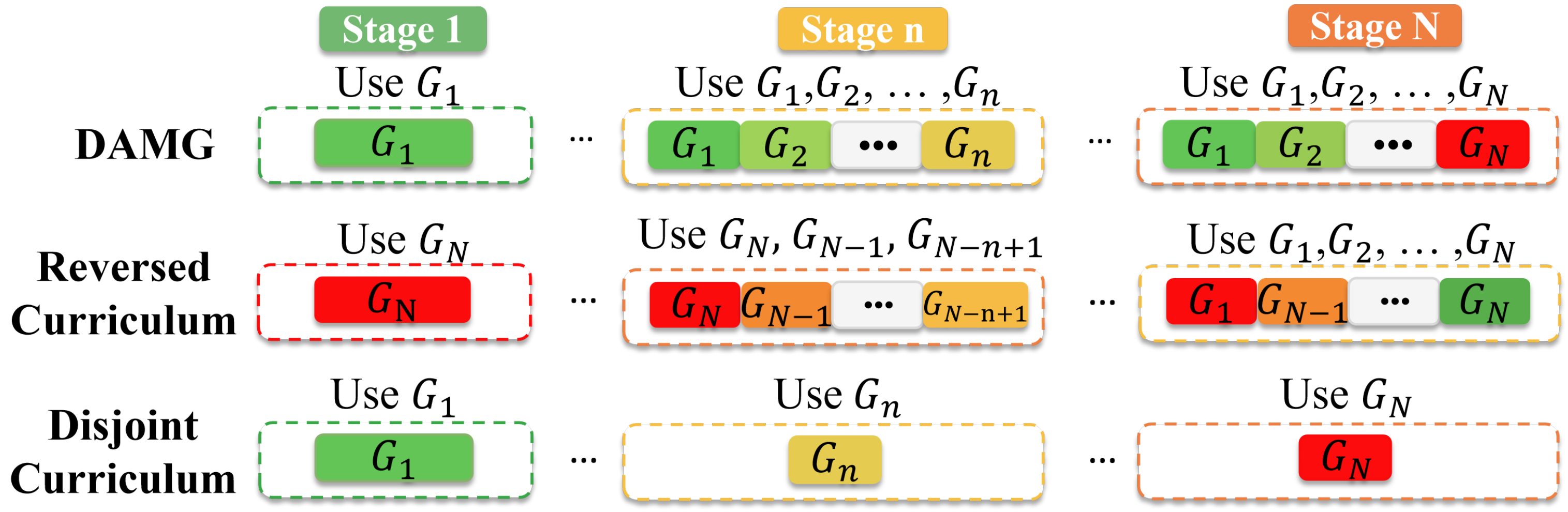}
\caption{Illustration of the data scheduling strategies used by DAMG, Reversed Curriculum, and Disjoint Curriculum.}
\label{fig:ablation_partition}
\end{figure}

We evaluate difficulty-aware data scheduling against Scratch and two curriculum variants. Reversed Curriculum presents hard samples before easy ones, whereas Disjoint Curriculum uses a separate difficulty subset at each stage without retaining earlier data. The scheduling strategies are illustrated in Figure~\ref{fig:ablation_partition}.

As shown in Figure~\ref{fig:data_schedule_ablation}(a), Scratch serves as the baseline, while DAMG reaches the target loss with the lowest computational cost. By progressively organizing training data from easy to hard, DAMG aligns curriculum difficulty with evolving model capability, enabling more efficient optimization and faster convergence. Disjoint Curriculum performs substantially worse, suggesting that isolating successive stages disrupts knowledge accumulation during pre-training.

Notably, Reversed Curriculum consistently outperforms Scratch across all evaluated settings, indicating that structured data partitioning alone yields a stronger optimization trajectory than randomly mixed training data. However, its reversed ordering misaligns sample difficulty with model capability, resulting in a consistent gap from DAMG. Figure~\ref{fig:data_schedule_ablation}(b) shows a similar trend in downstream performance, where DAMG achieves the highest average score. Overall, effective curriculum learning requires both structured data partitioning and capability-aware difficulty progression. Applying the same curriculum to Direct and Apollo also yields consistent gains, as shown in Appendix~\ref{app:dc_baselines}.

\subsubsection{Effectiveness of Width and Depth Expansion Designs}

We further examine the key designs in width and depth expansion. For width expansion, DAMG is compared with Dense Width Update, which optimizes all trainable parameters without progressive masking. For depth expansion, DAMG is compared with w/o Aux. Residual, where cloned layers are inserted without gating. Both variants use the same growth schedule and target architecture.

\begin{figure}[t]
\centering
\begin{minipage}{0.225\textwidth}
\centering
\includegraphics[width=\linewidth]{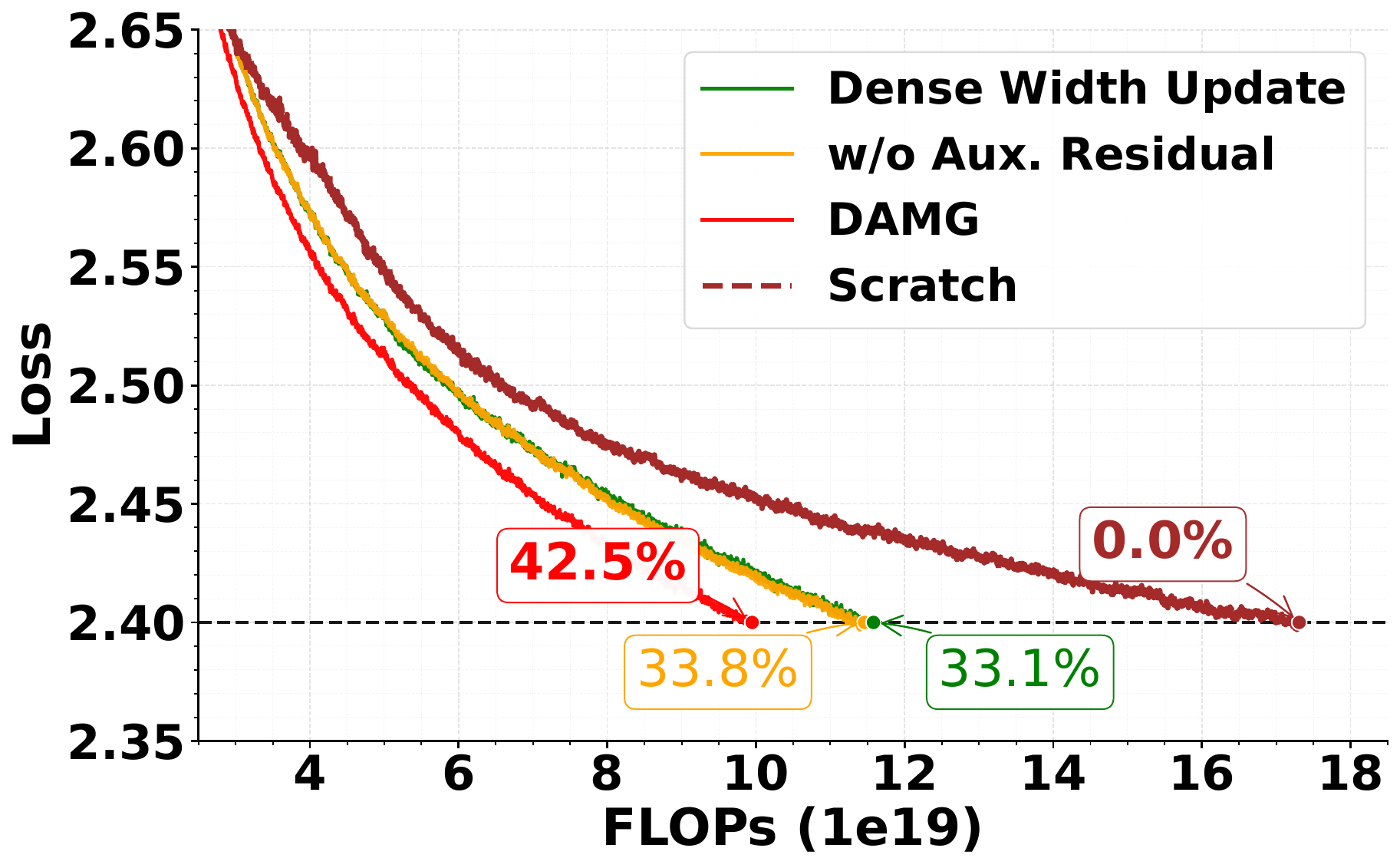}
\centerline{(a) Expansion ablations}
\end{minipage}
\hspace{0.01\textwidth}
\begin{minipage}{0.225\textwidth}
\centering
\includegraphics[width=\linewidth]{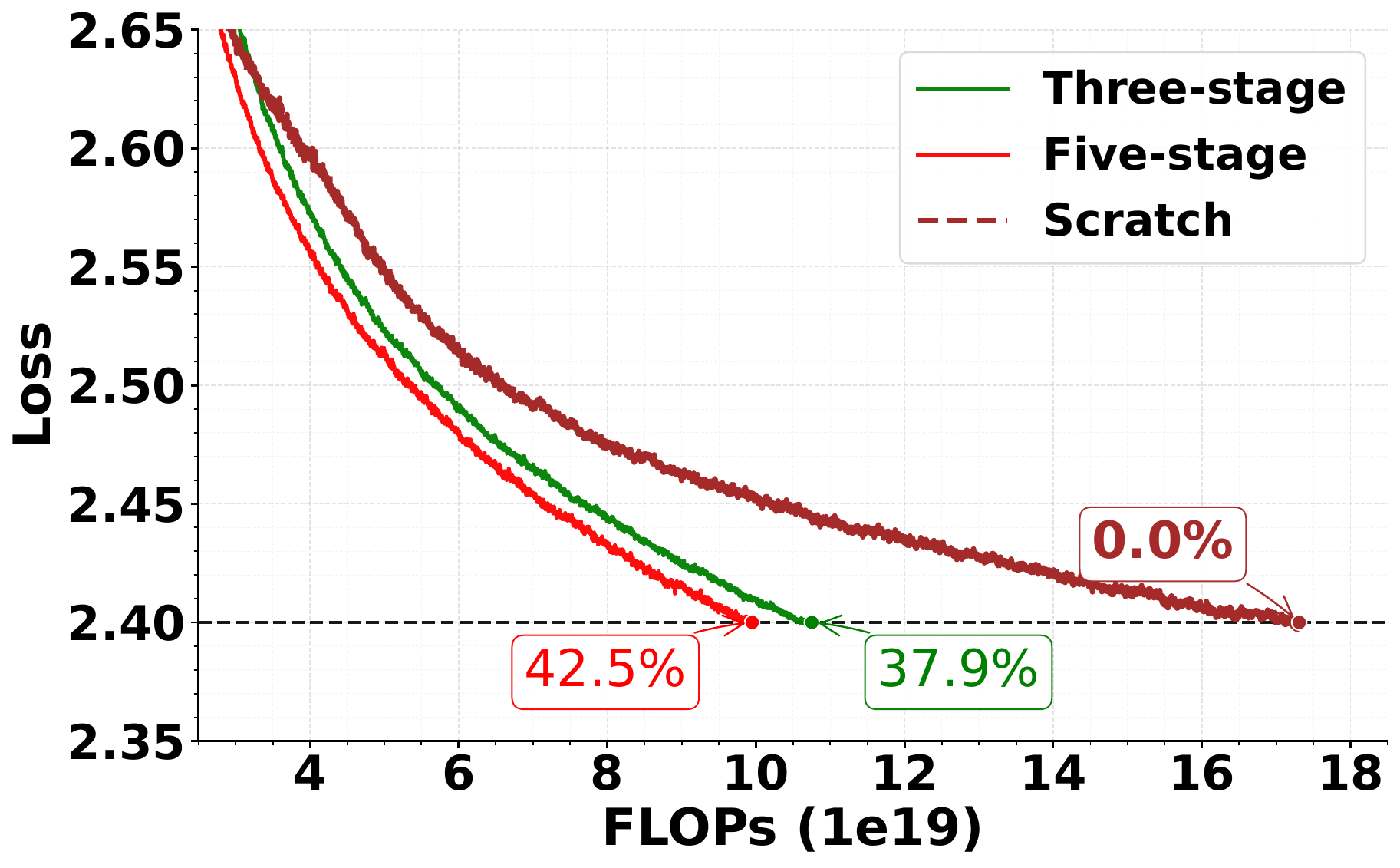}
\centerline{(b) Growth-stage ablation}
\end{minipage}
\caption{Ablation results for DAMG. Panel (a) compares DAMG with Dense Width Update and w/o Aux. Residual Gate to assess the width- and depth-expansion designs. Panel (b) compares the proposed five-stage growth schedule with a coarser three-stage variant.}
\label{fig:expansion_ablation}
\end{figure}

Figure~\ref{fig:width_depth_downstream_ablation}(a) shows that progressive sparse updates improve the average downstream score by 0.25 over Dense Width Update, with gains on SciQ, ARC-Easy, OpenBookQA, HellaSwag, and LogiQA. Figure~\ref{fig:width_depth_downstream_ablation}(b) shows that the auxiliary residual gate improves the average score by 0.42 over w/o Aux. Residual Gate, with gains on SciQ, BLiMP, ARC-Easy, ARC-Challenge, and WinoGrande.

As shown in Figure~\ref{fig:expansion_ablation}(a), DAMG requires the lowest cumulative training FLOPs, reducing them by 42.5\% relative to Scratch. Dense Width Update and w/o Aux. Residual Gate reduce FLOPs by 33.1\% and 33.8\%, respectively. These results support the contributions of progressive sparse updates and the auxiliary residual gate to pre-training efficiency.

Overall, both expansion designs improve model growth under the evaluated setting. Their combination reduces target-loss training FLOPs and improves average downstream performance. Post-expansion loss dynamics and detailed task-wise results are provided in Appendix~\ref{app:appendix_expansion_ablation_taskwise_results}.

\subsubsection{Five-Stage vs. Three-Stage Growth}

We finally examine the effect of growth granularity by comparing the proposed five stage schedule with a coarser three stage variant. Both settings grow the model to the same target scale, but differ in the number of intermediate transitions.

As shown in Figure~\ref{fig:expansion_ablation}(b), under the evaluated configuration, the five-stage schedule reaches the target with a 42.5\% training-FLOPs reduction relative to Scratch, compared with 37.9\% for the three-stage variant. These results indicate that finer growth granularity further improves computational efficiency under the evaluated setting.

\section{Conclusion}
This paper presents DAMG, a difficulty-aware model growth framework for efficient language model pre-training. DAMG expands model capacity through depth and width growth while aligning a cumulative difficulty curriculum with successive growth stages. Under the evaluated setting, DAMG reduces computational costs by 42.5\% compared with training from scratch and achieves the highest observed average downstream score among the compared methods. Ablation studies further support the contributions of progressive sparse updates, the auxiliary residual gate, and difficulty-aware scheduling during model growth.

\section*{Acknowledgments}
This work was supported by the National Natural Science Foundation of China (Grant No. 62572471), the Natural Science Foundation of Jiangsu Province (Grant No. BK20243051), and the Key Research and Development Program of
Jiangsu Province (Grant No. BE2023016).

\bibliography{aaai2027}


\clearpage
\appendix
\section*{Appendix}
\section{Appendix A: Module Wise Structural Expansion Details}
\label{app:module_expansion_details}

\begin{algorithm}[t]
\caption{Process of DAMG}
\label{alg:damg}
\small
\begin{algorithmic}[1]

\REQUIRE Training corpus $\mathcal{D}$ and
\texttt{microsoft/phi-2} scorer
\REQUIRE Five-stage growth configurations specified in
Table~\ref{tab:progressive_model_config}
\REQUIRE Stage-wise training and sparse update schedules specified in
Table~\ref{tab:training_hyperparameters}
\STATE Compute the vector
$E(x)=[H_1(x),H_{\alpha}(x),\mathrm{NLL}(x)]$
and
$D_{\mathrm{RS}}(x)=\mathrm{softmax}(E(x))^{\top}E(x)$
for each sample $x\in\mathcal{D}$

\STATE Sort samples within each source by $D_{\mathrm{RS}}(x)$
and construct token-balanced groups
$\mathcal{G}_1,\ldots,\mathcal{G}_5$

\STATE Initialize the 55M source model $f_{\theta}$

\FOR{$s=1$ to $5$}

    \IF{$s\in\{2,4\}$}
        \STATE Replicate selected middle layers and introduce
        the cloned layers through auxiliary residual gates
    \ELSIF{$s\in\{3,5\}$}
        \STATE Expand the hidden and feed-forward dimensions
        and obtain the trainable parameter set $M$
    \ENDIF

    \FOR{each training step $t$ in stage $s$}

        \STATE Sample $j\sim p_s$, where
        $p_s(j)=1/s$ for $1\leq j\leq s$,
        and sample $(x,y)$ from $\mathcal{G}_j$

        \IF{$s\in\{2,4\}$}
            \STATE Set
            $\displaystyle
            \alpha_i(t)=
            \alpha_{\max}
            \frac{1+\cos(\pi t/T_s)}{2}$
        \ENDIF

        \STATE $\mathcal{L}\leftarrow
        \mathrm{Loss}\!\left(f_{\theta}(x),y\right)$
        \STATE $\{g_i\}\leftarrow\mathcal{L}.\mathrm{backward}()$

        \IF{$s\in\{3,5\}$}
            \STATE Let $\{(\rho^{(r)},\lambda_r)\}_{r=1}^{R}$ denote the
            sparse ratios and phase proportions in
            Table~\ref{tab:training_hyperparameters}
            
            \STATE $\displaystyle
            r_t\leftarrow
            \min\left\{
            r:\frac{t}{T_s}\leq\sum_{u=1}^{r}\lambda_u
            \right\},
            \qquad
            \rho_t\leftarrow\rho^{(r_t)}$
            \STATE Compute
            $\displaystyle
            s_i=\frac{|w_i|}
            {\left(|g_i|+\delta\right)^{\alpha}}$
            for each $w_i\in M$
            \STATE Set
            $\displaystyle
            k=\left\lfloor(1-\rho_t)|M|\right\rfloor$
            and mask gradients outside the top-$k$ parameters
        \ENDIF

        \STATE Update $\theta$ using AdamW

    \ENDFOR
\ENDFOR

\ENSURE The trained 1.1B model $f_{\theta}$

\end{algorithmic}
\end{algorithm}

This appendix presents the complete DAMG training procedure and module-wise implementation details for width expansion. The algorithm summarizes the coordination among structural growth, progressive sparse updates, and cumulative difficulty-aware sampling.

\subsection{Width Expansion}

Width expansion constructs a target model with a larger configuration and copies source parameters into shape compatible regions. For a two dimensional parameter $W\in\mathbb{R}^{m\times n}$ and its widened version $W'\in\mathbb{R}^{m'\times n'}$, where $m'\geq m$ and $n'\geq n$, DAMG copies the inherited submatrix as
\begin{equation}
    W'_{1:m,1:n}=W .
\end{equation}
The newly introduced input columns are initialized near zero:
\begin{equation}
    W'_{1:m,n+1:n'}=\epsilon ,
    \qquad
    \epsilon \ll 1 .
\end{equation}
If $m'>m$, the remaining rows are initialized by copying rows from the constructed part of $W'$. This row copying reuses existing feature templates instead of assigning unrelated random values to new output channels.

For token embeddings, the vocabulary size is fixed and only the hidden dimension is widened. Given an embedding matrix $E\in\mathbb{R}^{|\mathcal{V}|\times d}$ and its widened version $E'\in\mathbb{R}^{|\mathcal{V}|\times d'}$, DAMG copies the inherited dimensions and initializes the new dimensions to zero:
\begin{equation}
    E'_{:,1:d}=E,
    \qquad
    E'_{:,d+1:d'}=0 .
\end{equation}
If the input embedding and language modeling head are tied, the expanded embedding is shared by both modules.

For one-dimensional normalization parameters, such as RMSNorm weights, DAMG copies the inherited entries and initializes newly introduced entries to one:

\[
\gamma'_{1:d}=\gamma,\qquad
\gamma'_{d+1:d'}=1.
\]

This initialization preserves the inherited normalization parameters and assigns unit scaling to newly introduced dimensions. However, since the RMSNorm denominator is computed over the expanded hidden dimension, the normalized activations are not strictly identical to those of the source model at initialization.

For fused attention projections, DAMG decomposes the fused query key value matrix according to the target attention layout. In multi head attention and grouped query attention, query projections are split by query heads, while key and value projections are split by key value groups. Each query head and each key or value group is widened using the same two dimensional expansion rule. The widened query, key, and value components are then merged back into the fused projection layout. This keeps the target grouped attention structure consistent during expansion.

For standard linear projections, including the attention output projection and the feed forward gate, up, and down projections, DAMG applies the inherited submatrix and copied row expansion rule directly. The newly introduced dimensions are recorded by expansion masks, which are later used by progressive sparse updates to control which candidate parameters receive effective updates.

\section{Appendix B: Model and Training Configurations}
\label{app:param}

All TinyLlama-based models follow the same causal Transformer architecture, using rotary position embeddings, RMSNorm, LLaMA-style MLPs, no bias terms, and non-parallel residual connections. The vocabulary size is fixed to 32,000 across the five TinyLlama model scales. The progressive growth path starts from a 55M model trained from scratch and alternates depth and width expansion until reaching the final 1.1B model. This consistent architectural family reduces confounding factors when evaluating model growth across different scales.

\begin{table}[t]
\centering
\small
\setlength{\tabcolsep}{3pt}
\resizebox{\linewidth}{!}{
\begin{tabular}{@{}ccccccc@{}}
\toprule
\textbf{Stage} & \textbf{Params} & \textbf{Layers} & \textbf{Hidden} & \textbf{FFN} & \textbf{Growth Type} & \textbf{Steps ($T_s$)} \\
\midrule
1 & 55M  & 8  & 512  & 1408 & Scratch & 8192   \\
2 & 69M  & 13 & 512  & 1408 & Depth   & 8192   \\
3 & 206M & 13 & 1024 & 2752 & Width   & 8192   \\
4 & 303M & 22 & 1024 & 2752 & Depth   & 8192   \\
5 & 1.1B & 22 & 2048 & 5632 & Width   & 102400 \\
\bottomrule
\end{tabular}
}
\caption{Model configurations used in the progressive growth path.}
\label{tab:progressive_model_config}
\end{table}

Table~\ref{tab:progressive_model_config} summarizes the growth path over five successive stages. Stage 1 trains a 55M model from scratch and provides the source checkpoint for later expansion. Stages 2 and 4 increase model depth by adding Transformer layers, while Stages 3 and 5 increase model width by enlarging the hidden dimension and feed forward intermediate size. The final stage receives most of the training budget because it corresponds to the target 1.1B scale model and has the strongest effect on final pre-training quality.

The progressive sparse-update schedule is controlled by two phase-wise lists. At each sparse phase, the \texttt{Sparse Ratio} specifies the fraction of newly introduced candidate parameters whose updates are temporarily masked. For example, a ratio of 0.4 masks 40\% of the candidates, whereas a ratio of 0.0 enables updates for all candidates. \texttt{Sparse step ratio} specifies the fraction of the width-expansion training budget allocated to each phase. Earlier phases use higher sparsity and shorter budgets, while the final phase applies dense updates for most of the training budget.

\begin{table}[t]
\centering
\small
\setlength{\tabcolsep}{7pt}
\begin{tabular}{@{}lr@{}}
\toprule
\textbf{Hyperparameter} & \textbf{Value} \\
\midrule
Number of devices & 16 \\
Global batch size & 512 \\
Micro batch size & 8 \\
Base learning rate & $4.0\times10^{-4}$ \\
Minimum learning rate & $4.0\times10^{-5}$ \\
AdamW $\beta_1$ & 0.9 \\
AdamW $\beta_2$ & 0.95 \\
Sparse Ratio $\rho$
& $[0.4,\,0.3,\,0.2,\,0.1,\,0.0]$ \\
Sparse Step Ratio $\lambda$
& $[0.04,\,0.04,\,0.04,\,0.04,\,0.84]$ \\
\bottomrule
\end{tabular}
\caption{General training hyperparameters shared across experiments.}
\label{tab:training_hyperparameters}
\end{table}

Table~\ref{tab:training_hyperparameters} reports the shared optimization settings. All experiments use 16 devices with a global batch size of 512 and a micro batch size of 8. The learning rate starts from $4.0\times10^{-4}$ and decays to $4.0\times10^{-5}$. AdamW is used with $\beta_1=0.9$ and $\beta_2=0.95$. The sparse schedule gradually releases the expanded parameter subspace, moving from high sparsity in early growth stages to full optimization in the final stage.

\subsection{Curriculum Schedule}
\label{app:curriculum_schedule}

DAMG uses a cumulative easy to hard curriculum during model growth. After computing the difficulty score for each training sample, we sort the corpus by difficulty and partition it into five difficulty groups, denoted as $\mathcal{G}_1,\ldots,\mathcal{G}_5$ from easiest to hardest. The partition is performed by token count rather than by document count, so each group contains approximately the same number of training tokens. This avoids bias caused by length differences across documents.

The curriculum is aligned with the five training stages of DAMG. At stage $s$, the sampler draws data from the cumulative prefix $\mathcal{G}_{1:s}$. Early stages focus on easier samples, while later stages progressively include harder samples without discarding previously used easier data. The sampling probability is uniform over the included difficulty groups and then uniform over packed token sequences within each group. For stage $s$, the probability of sampling from group $\mathcal{G}_j$ is
\begin{equation}
    p_s(j)
    =
    \begin{cases}
    \frac{1}{s}, & 1 \leq j \leq s, \\
    0, & j > s .
    \end{cases}
\end{equation}

The schedule used in the main experiments is shown in Table~\ref{tab:curriculum_schedule}. The final stage samples from all difficulty groups and therefore recovers the full training distribution.

\begin{table}[t]
\centering
\small
\begin{tabular}{@{}lcc@{}}
\toprule
Training stage & Available difficulty groups & Sampling probability \\
\midrule
Stage 1 & $\mathcal{G}_1$ & $p_1(1)=1$ \\
Stage 2 & $\mathcal{G}_1,\mathcal{G}_2$ & $p_2(j)=1/2$ \\
Stage 3 & $\mathcal{G}_1,\mathcal{G}_2,\mathcal{G}_3$ & $p_3(j)=1/3$ \\
Stage 4 & $\mathcal{G}_1,\ldots,\mathcal{G}_4$ & $p_4(j)=1/4$ \\
Stage 5 & $\mathcal{G}_1,\ldots,\mathcal{G}_5$ & $p_5(j)=1/5$ \\
\bottomrule
\end{tabular}
\caption{Curriculum schedule used by DAMG. Difficulty groups are sorted from easy to hard. Sampling is cumulative across stages and balanced by token count.}
\label{tab:curriculum_schedule}
\end{table}

To keep the comparison controlled, the curriculum changes only the sampling distribution over difficulty groups. The tokenizer, sequence length, global batch size, total training tokens, and packing strategy are the same as in the baseline runs. Samples are packed into fixed length sequences before training, and all budgets are counted by tokens rather than by raw document number.

We also preserve the source mixture when constructing difficulty groups. Difficulty partitioning is applied within each source subset before merging group specific pools. This prevents a difficulty group from being dominated by a particular corpus source, language pattern, or document format. During training, the sampler first selects a difficulty group according to the stage schedule and then samples packed sequences from the corresponding pool. This makes the curriculum reflect estimated optimization difficulty rather than uncontrolled shifts in corpus composition.

\subsection{Structural Expansion and Sparse Mask Overhead}

DAMG performs depth and width expansion at predefined growth boundaries. These operations copy inherited parameters, initialize newly introduced parameters, construct expanded tensors, and load the expanded model for subsequent training. They are applied only at growth boundaries and do not require dense forward and backward computation over the training corpus.

Progressive sparse updates use masks to control which candidate parameters are updated during each sparse phase. Once constructed, a mask is reused within that phase. Masked parameters still participate in the forward computation unless otherwise specified, so progressive sparse updates affect optimization rather than the validation architecture.

These operations are treated as implementation overhead rather than dense training FLOPs. Their role is to support transitions between growth stages, while cumulative training FLOPs measure the cost of model optimization across the full trajectory.

\subsection{Data Reordering Overhead}

After difficulty scores are computed, DAMG organizes training examples by estimated difficulty and applies the curriculum schedule during pre-training. This changes sampling order or sampling probabilities across stages, but does not introduce additional model forward or backward computation. Its cost mainly comes from sorting, bucketing, and indexing, and is treated as preprocessing overhead.

The fixed validation protocol is independent of this data reordering. Regardless of the curriculum schedule used during training, every method is evaluated on the same validation set. As a result, the efficiency comparison reflects how quickly each method improves on a shared distribution, rather than how easily it fits examples sampled at a particular curriculum stage.

\section{Appendix C: Additional Results on Larger Models}
\label{app:large_model}

To further examine whether DAMG can be applied beyond the TinyLlama scale experiments, we conduct additional experiments on two larger backbone families, Qwen3-8B and Llama-3.1-8B. For both backbones, we use the same five stage growth paradigm. The model starts from scratch training and then alternates depth expansion with width expansion until reaching the target scale. Due to computational resource constraints, these experiments use shorter training schedules than the main experiments, and should be viewed as scalability checks rather than a fully budgeted large scale pre-training study. The main claims of this paper are supported by the controlled experiments in the main setting, where training budgets, validation evaluation, and FLOPs accounting are consistently matched across methods. The model configurations are summarized in Table~\ref{tab:large_model_param}, and the corresponding training hyperparameters are reported in Table~\ref{tab:large_model_train_param}.

\begin{table*}[t]
\centering
\small
\setlength{\tabcolsep}{6pt}
\makebox[\textwidth]{
\begin{tabular}{@{}ccccccccc@{}}
\toprule
\textbf{Backbone} & \textbf{Growth Type} & \textbf{Params} & \textbf{Layers} & \textbf{Hidden} & \textbf{FFN} & \textbf{Heads} & \textbf{KV Heads} & \textbf{Train Steps} \\
\midrule
\multirow{5}{*}{Qwen3-8B} 
  & Scratch & 0.19B & 12 & 512  & 1536  & 4  & 2 & 2048 \\
  & Depth   & 0.22B & 20 & 512  & 1536  & 4  & 2 & 2048 \\
  & Width   & 1.63B & 20 & 2048 & 6144  & 16 & 8 & 2048 \\
  & Depth   & 2.43B & 36 & 2048 & 6144  & 16 & 8 & 2048 \\
  & Width   & 8.19B & 36 & 4096 & 12288 & 32 & 8 & 2048 \\
\midrule
\multirow{5}{*}{Llama-3.1-8B}
  & Scratch & 0.17B & 11 & 512  & 1792  & 4  & 2 & 2048 \\
  & Depth   & 0.20B & 18 & 512  & 1792  & 4  & 2 & 2048 \\
  & Width   & 1.54B & 18 & 2048 & 7168  & 16 & 8 & 2048 \\
  & Depth   & 2.34B & 32 & 2048 & 7168  & 16 & 8 & 2048 \\
  & Width   & 8.03B & 32 & 4096 & 14336 & 32 & 8 & 2048 \\
\bottomrule
\end{tabular}
}
\caption{Model configurations used for the larger backbone experiments. ``Hidden'' denotes the hidden dimension, and ``FFN'' denotes the intermediate size of the feed forward network.}
\label{tab:large_model_param}
\end{table*}

The progressive sparse update schedule follows the same principle as the main experiments. \texttt{Sparse Ratio} denotes the fraction of expanded candidate parameters that are masked out from effective optimization at each sparse phase. A larger value means that fewer candidate parameters are updated, while a value of 0.0 releases all candidate parameters for training. \texttt{Sparse\_step\_ratio} denotes the proportion of the sparse training budget assigned to each phase. Early phases use higher sparsity, while the final phase uses dense training for most of the optimization budget.

\begin{table}[t]
\centering
\small
\setlength{\tabcolsep}{5pt}
\begin{tabular}{@{}lcc@{}}
\toprule
\textbf{Hyperparameter} & \textbf{Qwen3-8B} & \textbf{Llama-3.1-8B} \\
\midrule
Num Devices & 8 & 8 \\
Global BS & 1024 & 1024 \\
Micro BS & 4 & 4 \\
Seq Len & 2048 & 2048 \\
Base LR & $8.0\times10^{-5}$ & $3.0\times10^{-4}$ \\
Min LR & $8.0\times10^{-6}$ & $3.0\times10^{-5}$ \\
Sparse Ratio & [0.4, 0.3, 0.2, 0.1, 0.0] & [0.4, 0.3, 0.2, 0.1, 0.0] \\
Sparse step ratio & [0.1, 0.1, 0.1, 0.1, 0.6] & [0.1, 0.1, 0.1, 0.1, 0.6] \\
\bottomrule
\end{tabular}
\caption{Training hyperparameters for the larger backbone experiments.}
\label{tab:large_model_train_param}
\end{table}

\begin{figure*}[t]
\centering
\begin{minipage}{0.49\textwidth}
\centering
\includegraphics[width=\linewidth]{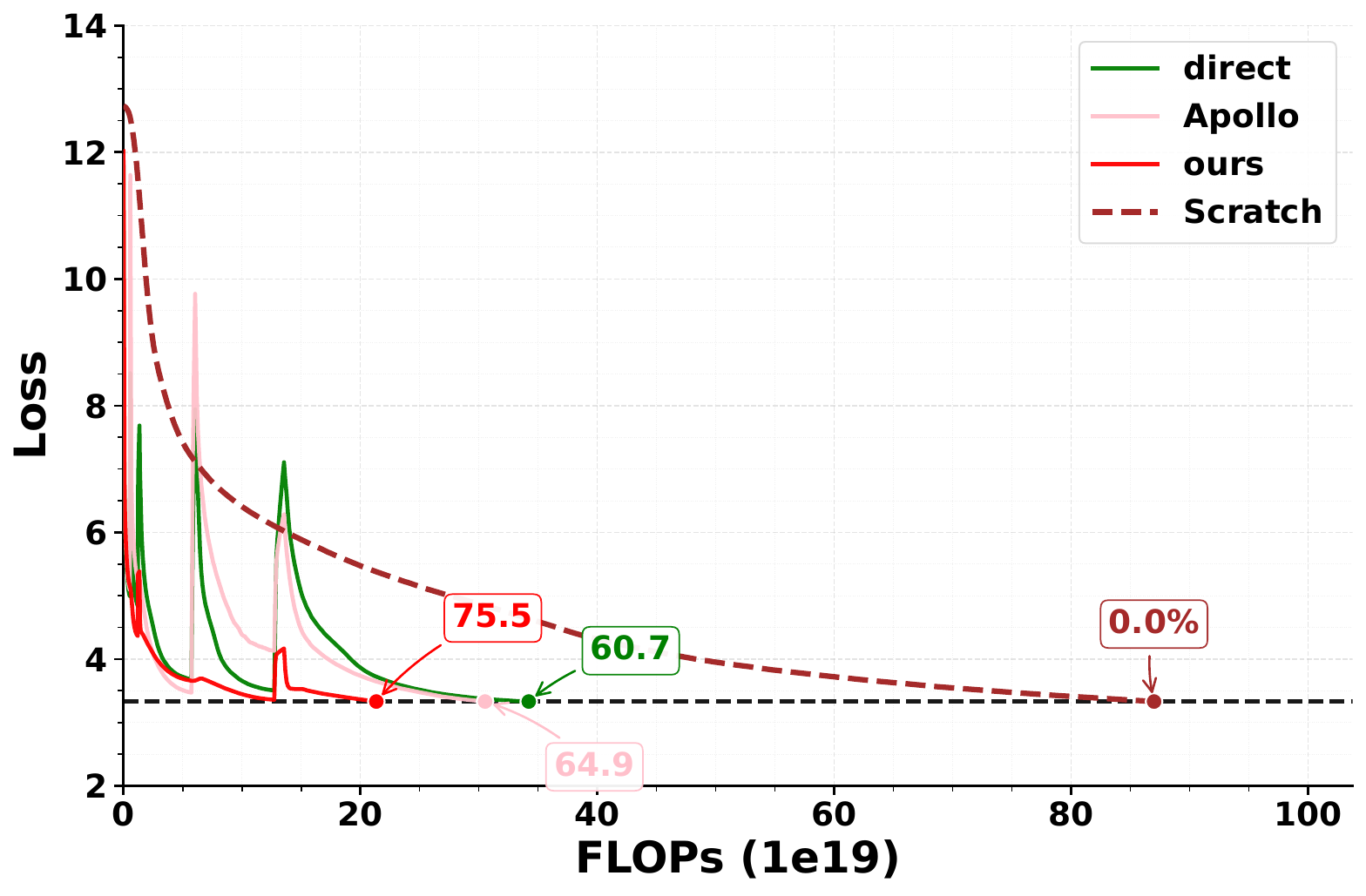}
\centerline{(a) Qwen3-8B}
\end{minipage}
\hfill
\begin{minipage}{0.49\textwidth}
\centering
\includegraphics[width=\linewidth]{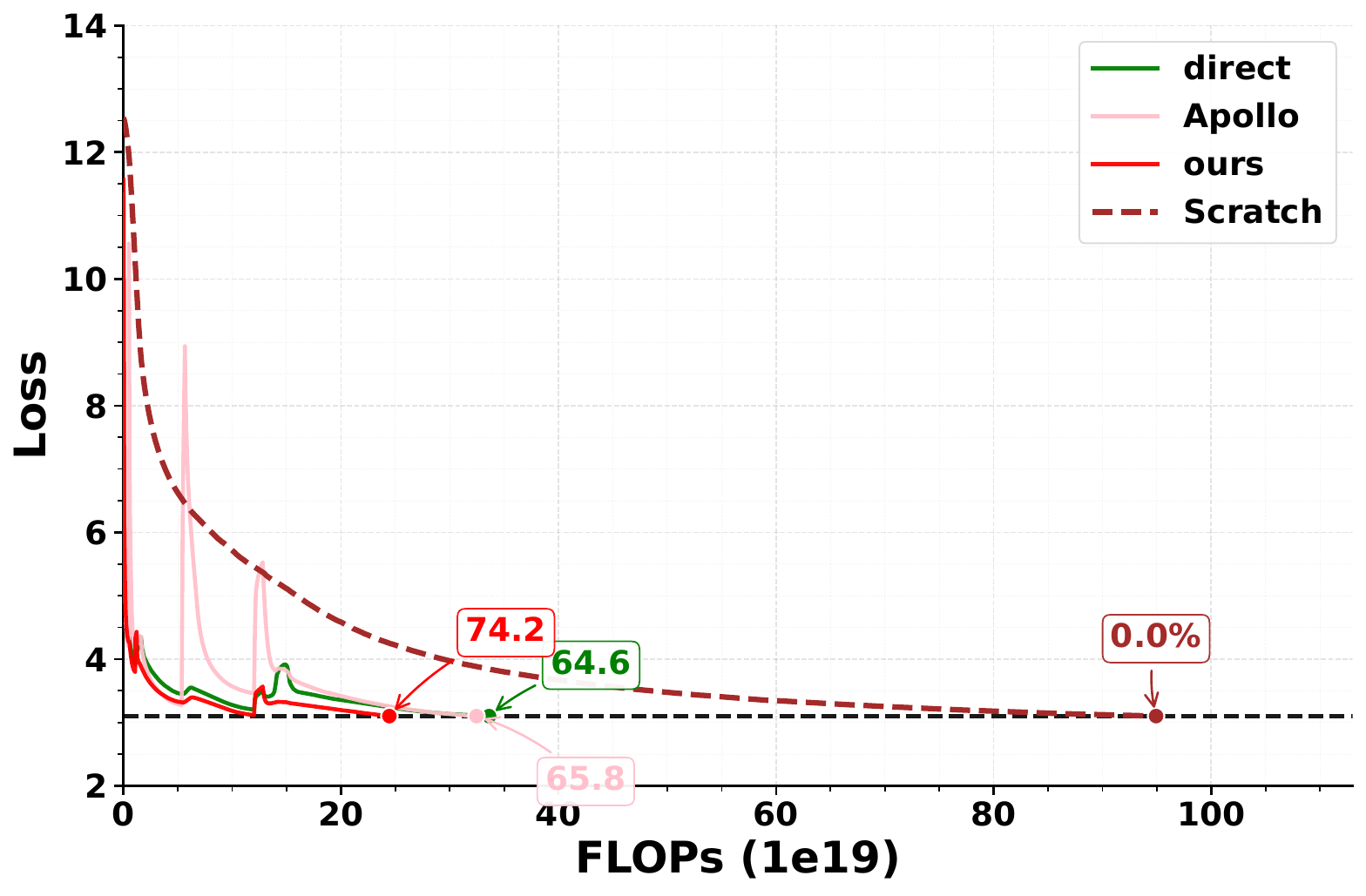}
\centerline{(b) Llama-3.1-8B}
\end{minipage}
\caption{Pre-training acceleration on larger backbones. DAMG reaches the target loss with lower computational cost than Direct and Apollo on both Qwen3-8B and Llama-3.1-8B.}
\label{fig:qwen3_llama3}
\end{figure*}

As shown in Figure~\ref{fig:qwen3_llama3}, DAMG improves pre-training efficiency on both larger backbones under matched experimental settings. On Qwen3-8B, DAMG reduces computational costs by 75.5\% compared with training from scratch, exceeding the reductions of 60.7\% and 64.9\% achieved by Direct and Apollo, respectively. On Llama-3.1-8B, DAMG reduces computational costs by 74.2\%, compared with 64.6\% for Direct and 65.8\% for Apollo. These results suggest that DAMG can be extended to larger architectural configurations, although the shorter schedule means that they should be interpreted as preliminary scalability evidence rather than fully optimized large-model pre-training results.

\begin{table*}[t]
\centering
\scriptsize
\setlength{\tabcolsep}{4pt}
\makebox[\textwidth]{
\begin{tabular}{@{}ccccccccccccc|c@{}}
\toprule
Backbone & Method & ARC-C & ARC-E & BLiMP & HellaSwag & LAMBADA & LogiQA & OpenBookQA & PIQA & SciQ & WinoGrande & Avg. & PPL$\downarrow$ \\
\midrule
\multirow{4}{*}{Llama-3.1-8B} 
& Scratch & 24.06 & 41.75 & 78.35 & 33.84 & 17.27 & 26.11 & 27.40 & 63.33 & 61.50 & 49.72 & 42.33\,{\textcolor{black}{(0.00\%)}} & 22.01 \\
& Direct   & \textbf{24.83} & 42.00 & 81.82 & 36.63 & 28.22 & 26.42 & 27.80 & 66.00 & 62.00 & \textbf{51.54} & 44.73\,{\textcolor{red}{(+5.67\%)}} & 20.02 \\
& Apollo   & 24.23 & 42.09 & 81.74 & 35.94 & 26.76 & \textbf{28.88} & 28.60 & 65.89 & 61.30 & 51.22 & 44.67\,{\textcolor{red}{(+5.53\%)}} & 20.21 \\
& DAMG     & 24.06 & \textbf{43.18} & \textbf{82.53} & \textbf{38.92} & \textbf{31.09} & 26.73 & \textbf{29.20} & \textbf{66.70} & \textbf{65.80} & 50.04 & \textbf{45.83}\,{\textcolor{red}{\textbf{(+8.27\%)}}} & \textbf{19.56} \\
\midrule
\multirow{4}{*}{Qwen3-8B} 
& Scratch & 22.53 & 34.93 & 74.10 & 28.60 & 12.13 & 24.58 & 24.60 & 59.58 & 53.30 & 51.46 & 38.58\,{\textcolor{black}{(0.00\%)}} & 28.17 \\
& Direct   & 20.90 & 36.20 & 75.29 & 28.26 & 14.59 & 25.19 & 24.60 & 61.53 & 54.20 & \textbf{52.09} & 39.29\,{\textcolor{red}{(+1.84\%)}} & 27.75 \\
& Apollo   & 22.61 & 36.28 & 75.81 & 29.57 & 14.34 & \textbf{29.03} & 24.60 & 61.10 & 56.10 & 50.36 & 39.98\,{\textcolor{red}{(+3.63\%)}} & 23.90 \\
& DAMG     & \textbf{23.38} & \textbf{39.10} & \textbf{76.74} & \textbf{32.72} & \textbf{24.98} & 26.57 & \textbf{26.20} & \textbf{63.55} & \textbf{59.90} & 51.54 & \textbf{42.47}\,{\textcolor{red}{\textbf{(+10.08\%)}}} & \textbf{20.92} \\
\bottomrule
\end{tabular}
}
\caption{Downstream performance on larger backbones. The best result within each backbone group is shown in bold.}
\label{tab:qwen3_llama3}
\end{table*}

\begin{figure*}[t]
\centering
\begin{minipage}{0.33\textwidth}
\centering
\includegraphics[width=\linewidth]{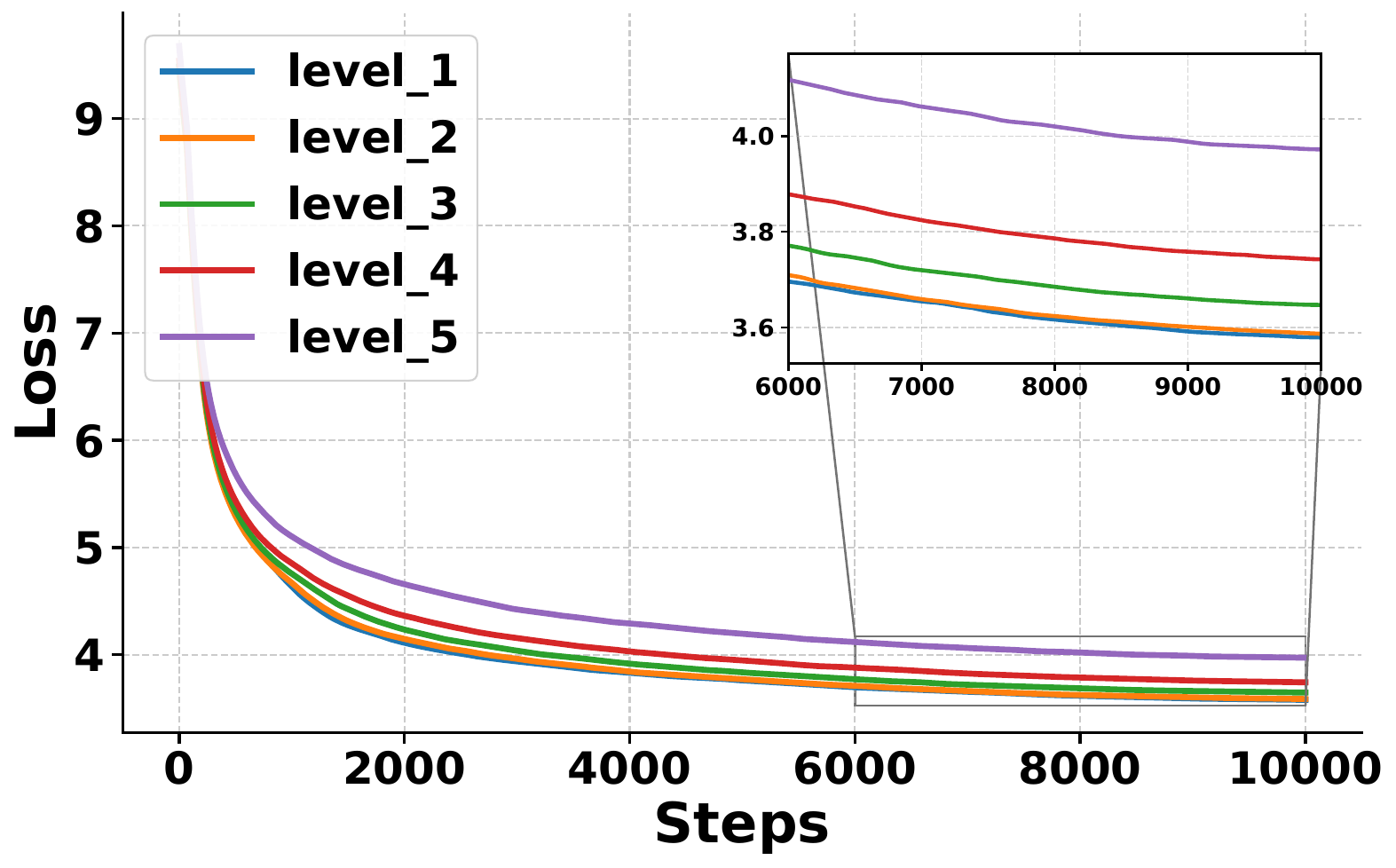}
\centerline{(a) TinyLlama 69M}
\end{minipage}
\hfill
\begin{minipage}{0.33\textwidth}
\centering
\includegraphics[width=\linewidth]{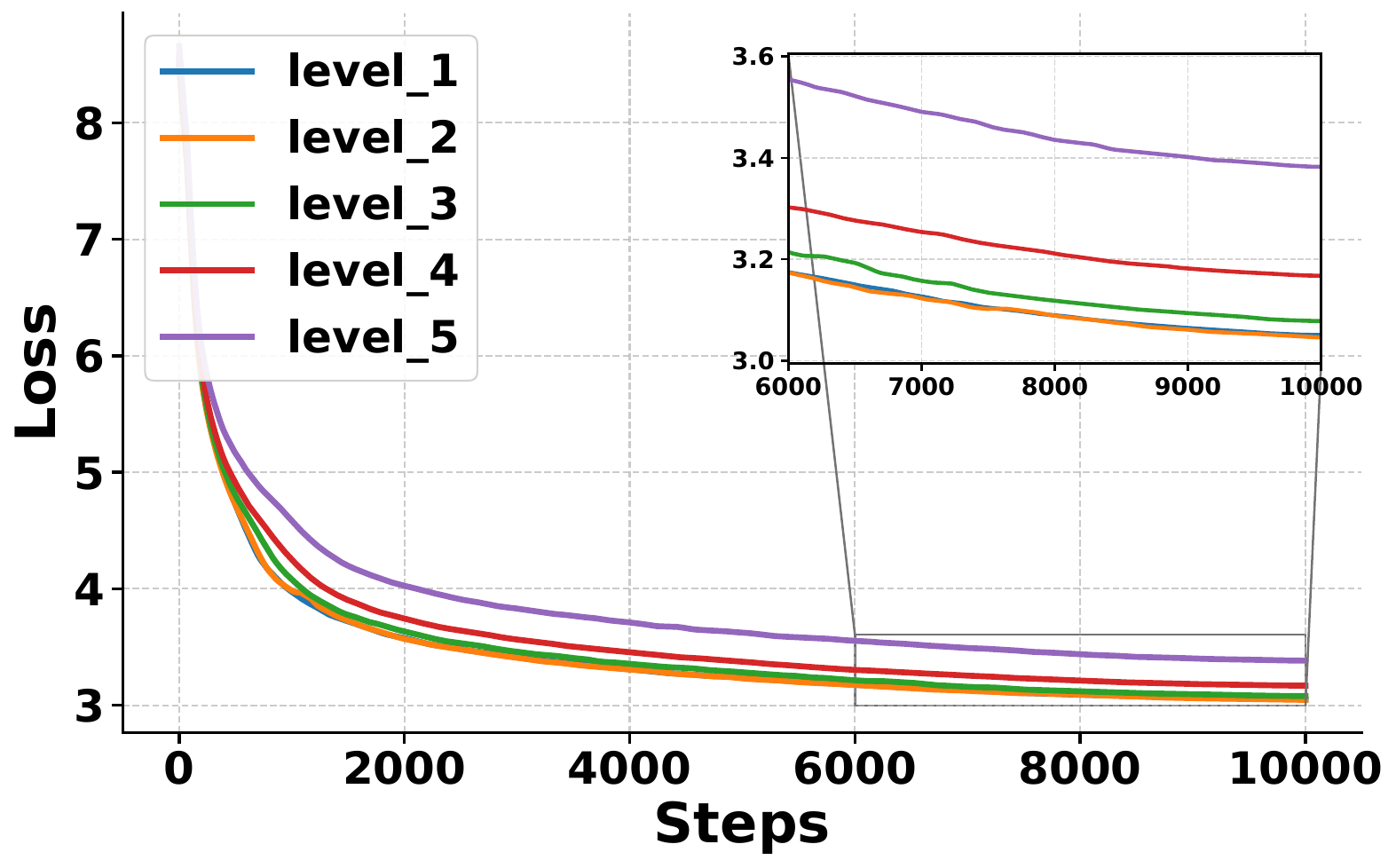}
\centerline{(b) TinyLlama 303M}
\end{minipage}
\hfill
\begin{minipage}{0.33\textwidth}
\centering
\includegraphics[width=\linewidth]{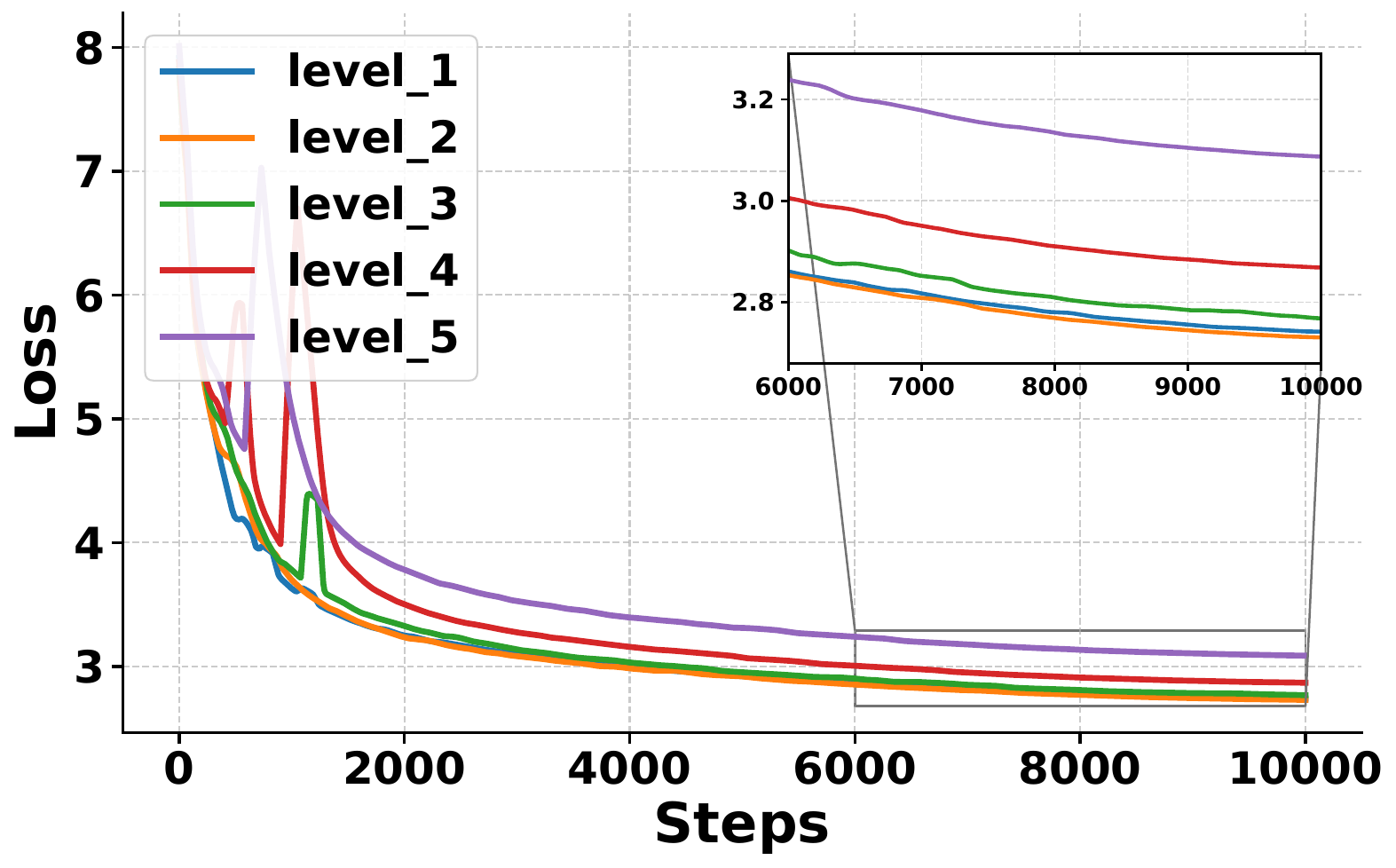}
\centerline{(c) TinyLlama 1.1B}
\end{minipage}

\vspace{0.8em}

\begin{minipage}{0.49\textwidth}
\centering
\includegraphics[width=\linewidth]{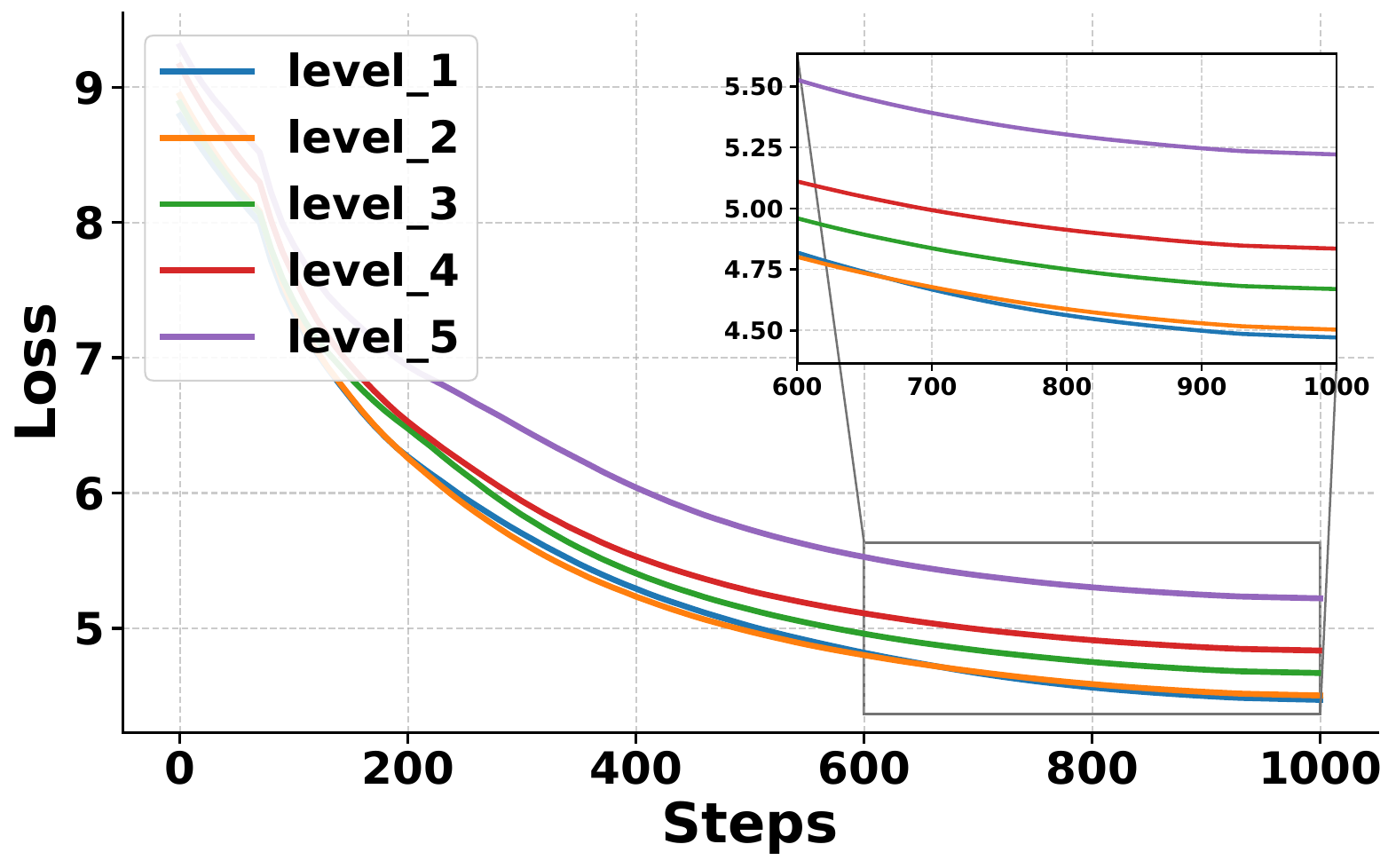}
\centerline{(d) Qwen3 8B}
\end{minipage}
\hfill
\begin{minipage}{0.49\textwidth}
\centering
\includegraphics[width=\linewidth]{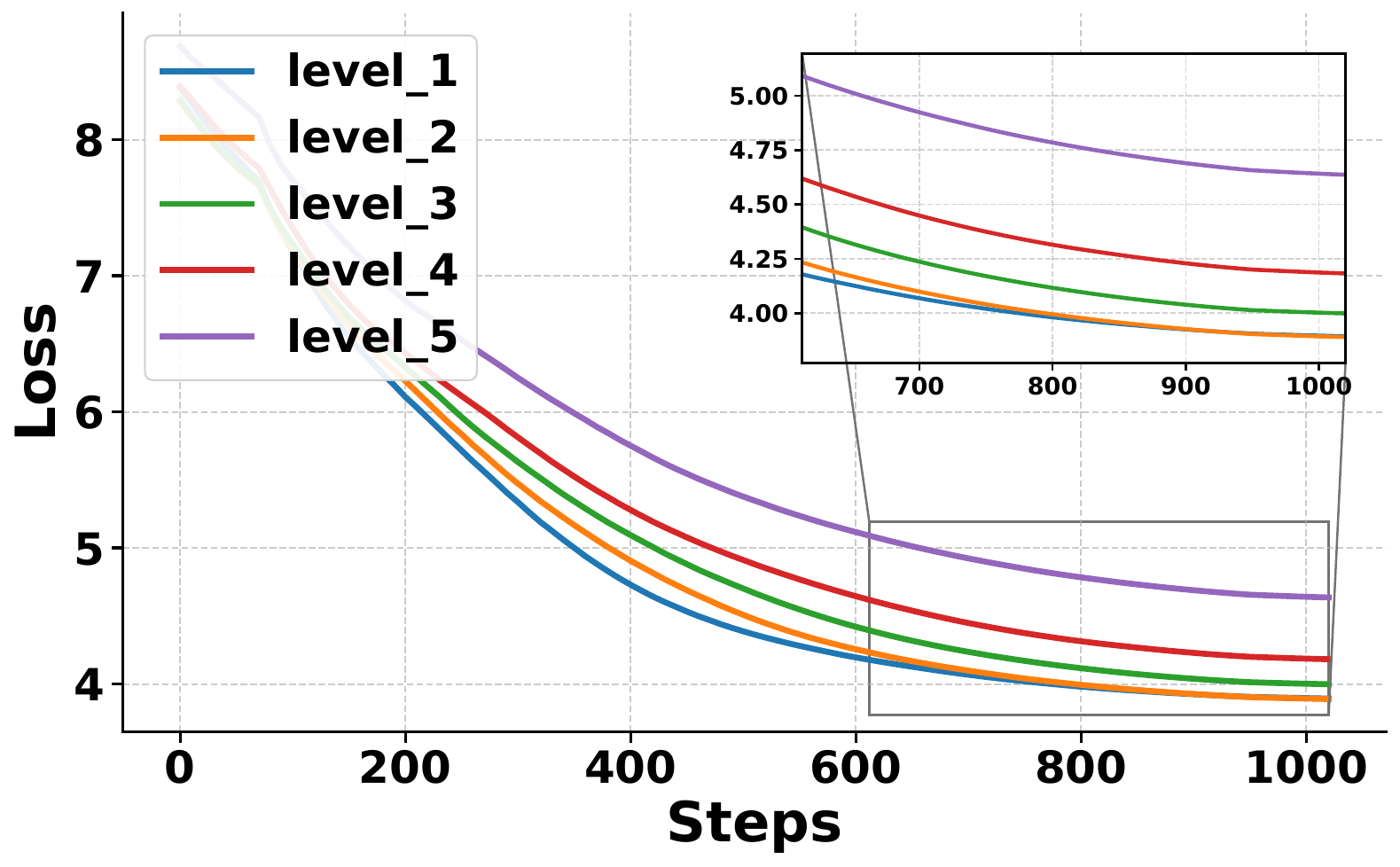}
\centerline{(e) Llama 3.1 8B}
\end{minipage}

\caption{Cross model validation of difficulty ordering. The same difficulty partitioned data preserve a consistent loss ordering across model scales and backbone families, where higher difficulty levels generally lead to higher training loss.}
\label{fig:appendix_cross_model_difficulty_loss_ordering}
\end{figure*}

Table~\ref{tab:qwen3_llama3} reports downstream performance on ten benchmarks. For Llama-3.1-8B, DAMG achieves the best average score of 45.83 and obtains the best result on seven benchmarks, including ARC-Easy, BLiMP, HellaSwag, LAMBADA, OpenBookQA, PIQA, and SciQ. For Qwen3-8B, DAMG achieves the best average score of 42.47 and obtains the best result on eight benchmarks, including ARC-Challenge, ARC-Easy, BLiMP, HellaSwag, LAMBADA, OpenBookQA, PIQA, and SciQ. These results suggest that DAMG improves both pre-training efficiency and downstream model quality on larger backbone families under the evaluated setting.

\section{Appendix D: Cross Model Validation of Difficulty Ordering}
\label{app:diff_datasets}

This appendix provides additional evidence for the validity of the proposed difficulty estimation. The difficulty groups are constructed according to the difficulty score defined in Section~\ref{subsec:data_schedule}, where \texttt{level\_1} denotes the easiest group and \texttt{level\_5} denotes the hardest group. We examine whether this ordering remains meaningful when the same difficulty partitioned data are used to train larger models and different backbone families.

As shown in Figure~\ref{fig:appendix_cross_model_difficulty_loss_ordering}, the loss curves preserve a clear difficulty dependent ordering across model scales. For TinyLlama 303M and TinyLlama 1.1B, the hardest group, \texttt{level\_5}, consistently maintains higher loss than easier groups, while lower difficulty levels converge faster and reach lower loss. These observations indicate that the fixed partition remains informative beyond the scoring model, although they do not establish a model-independent or universally transferable definition of difficulty.

The same trend also appears on larger backbone families, including Qwen3-8B and Llama-3.1-8B. Although these models have larger capacity and different architectural configurations, harder groups still produce higher loss, while easier groups remain easier to optimize. This suggests that the difficulty partition is not overfitted to the small scoring model, but captures a transferable notion of data difficulty across model scales and families.

These results support the use of the proposed difficulty score for curriculum construction. Since the ordering remains meaningful on larger models, difficulty groups estimated from a smaller scoring model can still provide useful training signals for later growth stages. This property improves practical scalability, because difficulty estimation can be performed before large scale growth while the resulting curriculum remains effective for subsequent larger models.

\section{Appendix E: Effect of Difficulty Curriculum on Growth Baselines}
\label{app:dc_baselines}

To further examine whether the benefit of difficulty-aware data scheduling is specific to DAMG or can also improve existing growth methods, we apply the same difficulty curriculum to two representative baselines, Direct and Apollo. We denote these variants as Direct+DC and Apollo+DC, where ``DC'' means that the baseline follows the same difficulty-based curriculum partition used in DAMG while keeping its original structural expansion rule unchanged.

\begin{figure}[!t]
    \centering
    \includegraphics[width=0.95\linewidth]{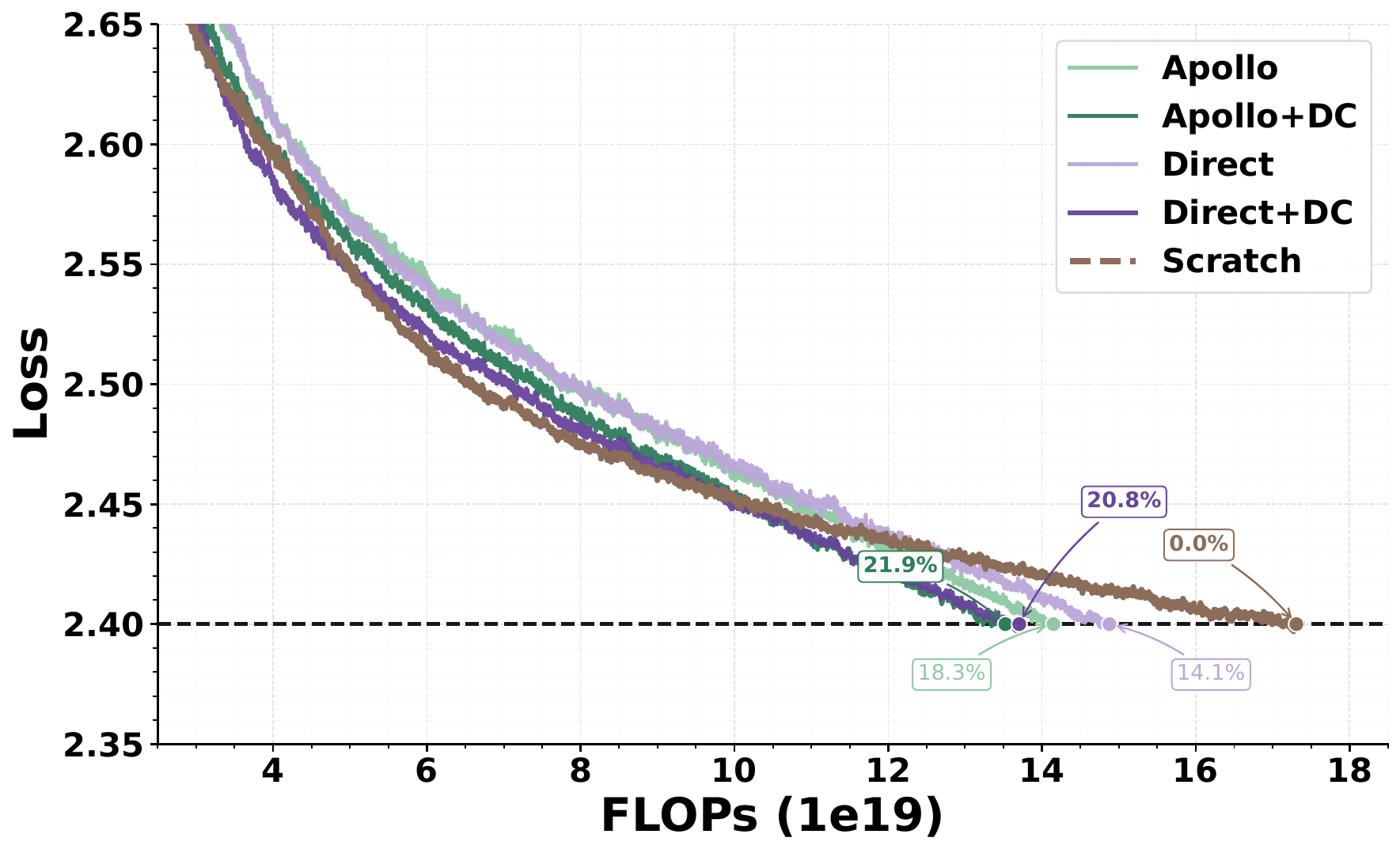}
    \caption{Effect of difficulty curriculum on Direct and Apollo. ``+DC'' denotes applying the same difficulty curriculum used in DAMG while keeping the original structural expansion rule unchanged.}
    \label{fig:dc_baselines}
\end{figure}

Figure~\ref{fig:dc_baselines} reports the pre-training acceleration comparison under cumulative training FLOPs. All methods are evaluated on the same fixed held-out validation set. Compared with the original baselines, adding difficulty curriculum improves the target-loss crossing point for both methods. Apollo obtains an acceleration of 18.3\% over Scratch, while Apollo+DC improves this to 21.9\%. Similarly, Direct improves from 14.1\% to 20.8\% after using the difficulty curriculum.

These results show that difficulty-aware scheduling consistently improves the optimization efficiency of existing model growth methods. The gains observed for both Direct and Apollo indicate that this benefit is not specific to DAMG, but generalizes across different structural expansion strategies. These findings support the hypothesis that progressively increasing data difficulty is better suited to the evolving training dynamics of a growing model than maintaining a fixed training distribution.

\section{Appendix F: Detailed Downstream Results of Expansion Ablations}
\label{app:appendix_expansion_ablation_taskwise_results}

This appendix reports the post-expansion loss dynamics and detailed task-wise downstream results for the width and depth expansion ablations.

\begin{figure}[!t]
\centering
\includegraphics[width=1.0\linewidth]{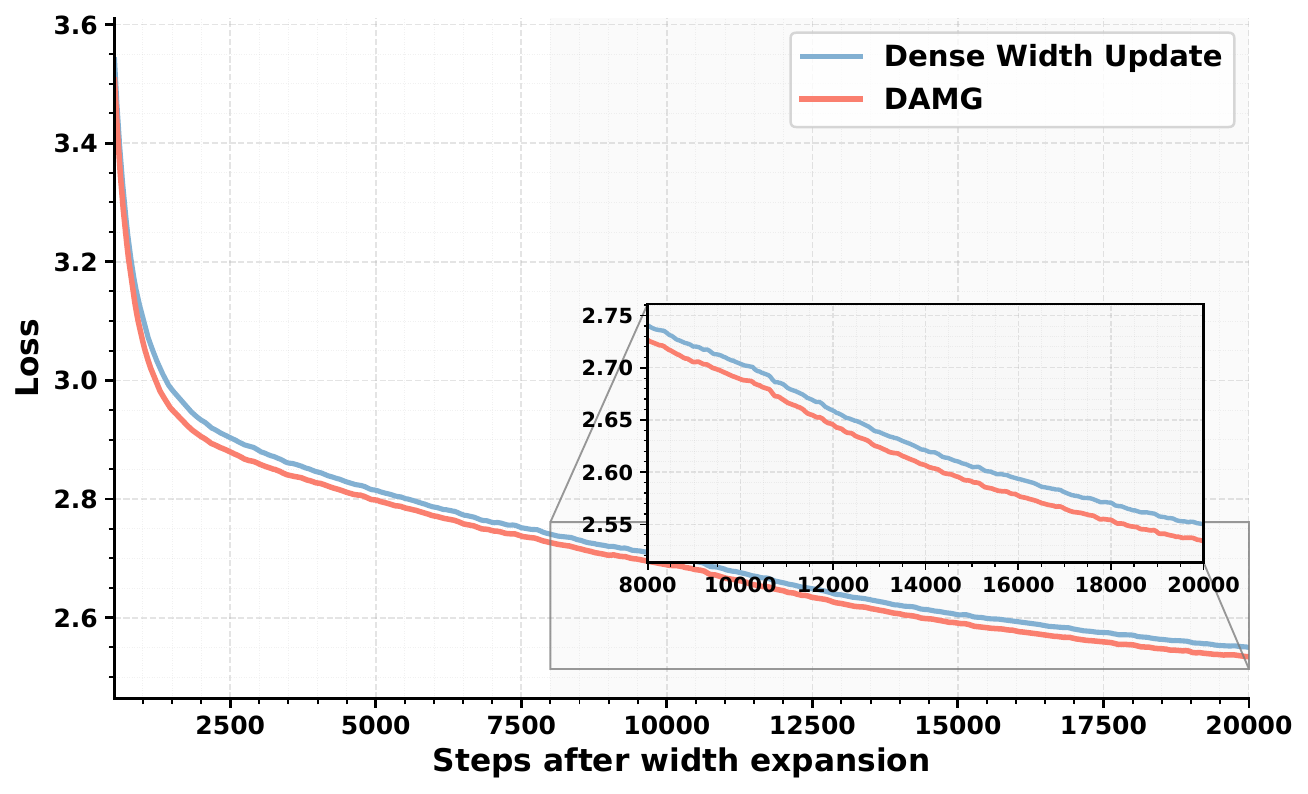}
\caption{Loss trajectories after width expansion. DAMG uses progressive sparse updates, while Dense Width Update optimizes all trainable parameters without progressive masking.}
\label{fig:appendix_width_expansion_loss}
\end{figure}

As shown in Figure~\ref{fig:appendix_width_expansion_loss}, DAMG maintains lower loss than Dense Width Update over the displayed interval after width expansion. This result indicates that progressive sparse updates improve post-expansion optimization under the evaluated schedule.

\begin{figure*}[t]
\centering
\includegraphics[width=0.98\textwidth]{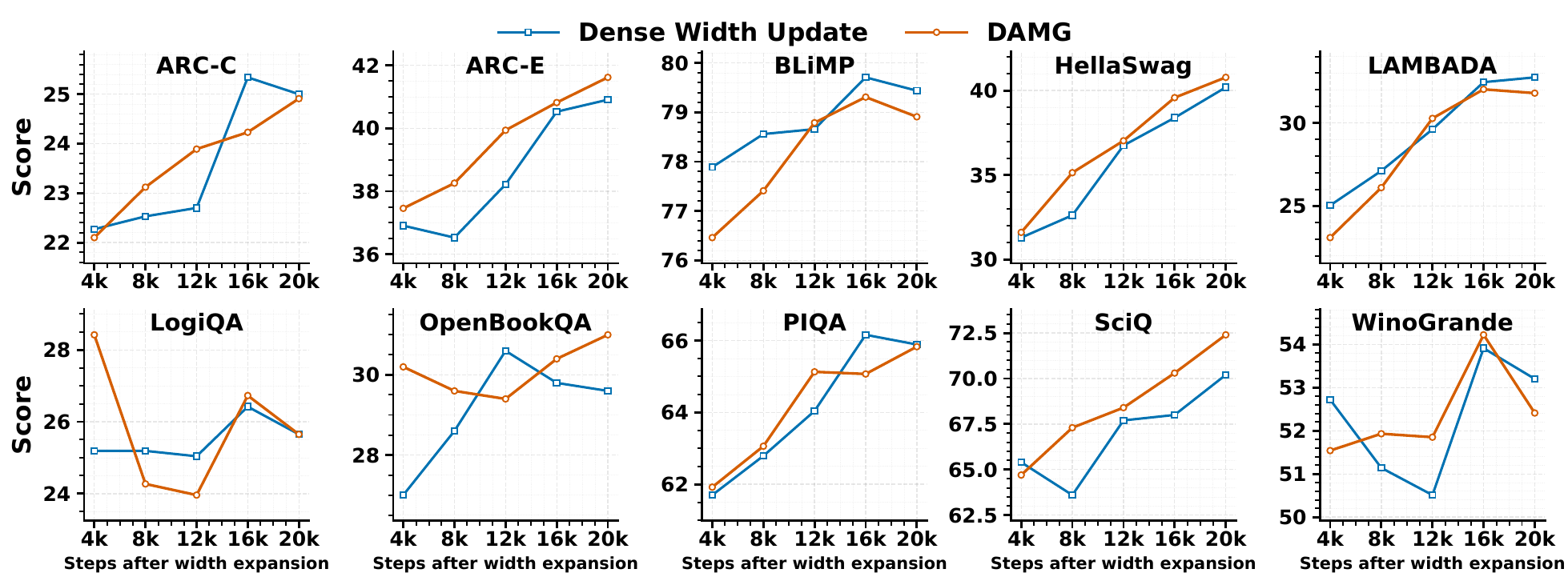}
\caption{Task-wise downstream results of the width-expansion ablation. DAMG uses progressive sparse updates, while Dense Width Update optimizes all trainable parameters without progressive masking.}
\label{fig:width_taskwise_downstream}
\end{figure*}

Figure~\ref{fig:width_taskwise_downstream} compares DAMG with Dense Width Update across downstream tasks. DAMG improves several benchmarks, including ARC-Easy, HellaSwag, SciQ, and LAMBADA. Although Dense Width Update remains competitive on some tasks, its gains are less consistent across the evaluated benchmarks. Together with the lower post-expansion loss and higher average score, these results support progressive sparse updates over direct dense optimization.

\begin{figure*}[t]
\centering
\includegraphics[width=0.98\textwidth]{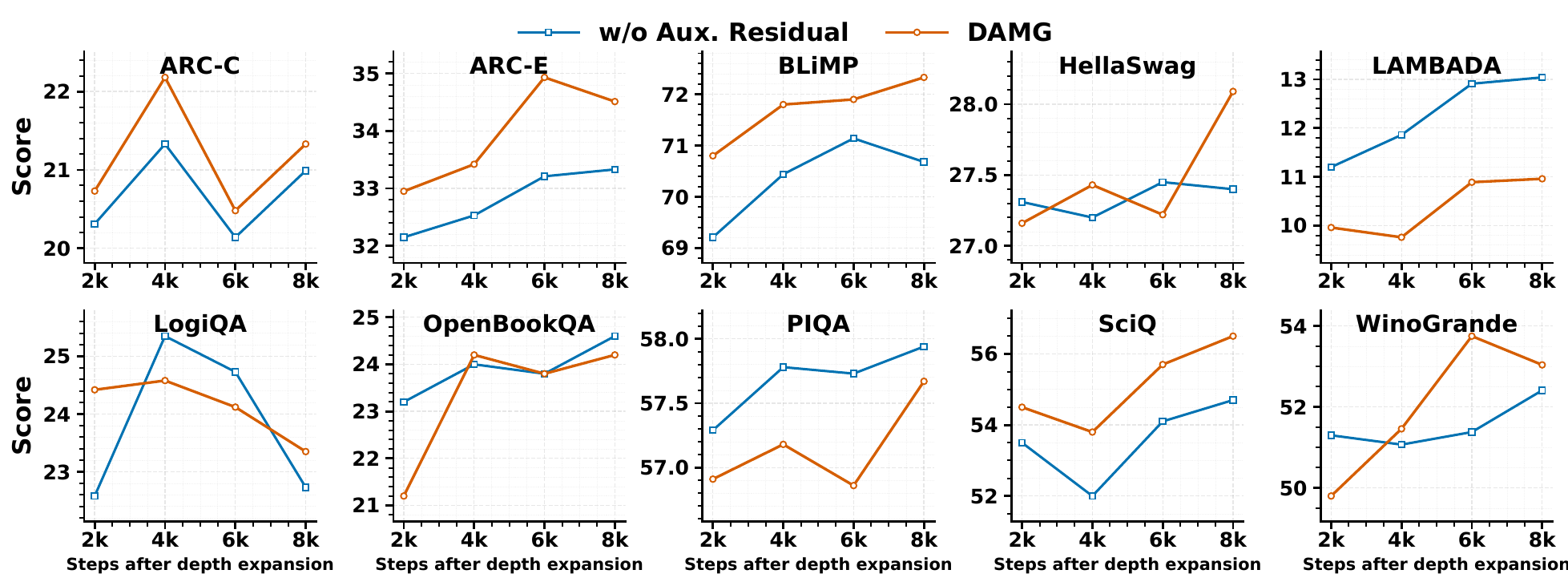}
\caption{Task-wise downstream results of the depth-expansion ablation. DAMG uses the auxiliary residual gate, while w/o Aux. Residual Gate removes it.}
\label{fig:depth_taskwise_downstream}
\end{figure*}

Figure~\ref{fig:depth_taskwise_downstream} reports the task-wise results for depth expansion. Compared with w/o Aux. Residual Gate, DAMG achieves better or competitive performance on multiple tasks, including ARC-Challenge, ARC-Easy, BLiMP, HellaSwag, SciQ, and WinoGrande. Together with the higher average score, these results support the auxiliary residual gate under the evaluated growth schedule.

Overall, the post-expansion loss and task-wise results support both expansion designs under the evaluated configurations. Progressive sparse updates improve width-expansion optimization, while the auxiliary residual gate improves the contribution of newly inserted layers.

\end{document}